\documentclass[12pt, a4paper,onecolumn]{article}
\usepackage{authblk}
\usepackage{cite}
\usepackage{amssymb,amsmath,amsthm, empheq}
\usepackage{mathtools} 
\usepackage{verbatim}
\usepackage[margin=1in]{geometry}
\usepackage[utf8]{inputenc}
\usepackage{csquotes}
\usepackage[linesnumbered,ruled,lined,boxed]{algorithm2e}
\usepackage{dsfont}
\usepackage[usenames, dvipsnames]{color}
\usepackage{setspace}
\usepackage{hyperref}
\usepackage[title]{appendix}
\usepackage{comment}
\usepackage[english]{babel}
\usepackage{graphicx}
\usepackage{float}
\usepackage{multirow}
\usepackage{graphicx}
\usepackage{caption}
\usepackage{subcaption}
\usepackage{titlesec}
\usepackage{enumitem}
\graphicspath{ {./imgs/} }
\usepackage{pdflscape}
\usepackage{xurl}
\usepackage{xcolor}
\usepackage{booktabs}
\usepackage{array}
\usepackage{textcomp}

\newcommand{\pr}{\textbullet}
\newcommand{\se}{\textcolor{gray}{\textopenbullet}}
\newcommand{\no}{}
\newcommand{\LP}[1]{\textbf{#1}}
\newcommand{\LS}[1]{\textcolor{gray}{#1}}

\title{Cross-Layer Cooperative Intelligence in Assistive and Rehabilitative Robots- A Futuristic Perspective}
\author[]{Sheikh-Waqas Akhtar}
\affil[]{Université Paris-Est Créteil}
\affil[]{sheikh-waqas.akhtar@u-pec.fr}
\date{}

\begin{document}
	
	\maketitle
	
	\begin{abstract}\label{abs}
		Assistive and rehabilitative robots are evolving from executing pre-programmed motions toward becoming cooperative partners that share physical space, physical load, and decision authority with humans. However, their architectures remain compartmentalized, with perception, planning, control, safety, and learning modules operating largely independently. We argue that this fragmentation is a fundamental barrier to safe, adaptive, and trustworthy cooperation. We propose Cross-Layer Cooperative Intelligence (CLCI), a knowledge-centred architecture in which heterogeneous knowledge continuously flows across the control hierarchy, connecting high-level reasoning about human intent and task semantics with cooperative planning, physical actuation, and feedback. We identify eleven cooperative capabilities, six categories of knowledge, and a lifecycle encompassing knowledge acquisition, representation, fusion, reasoning, verification, updating, and sharing. We further introduce a three-state mathematical formulation in which physical, knowledge, and cooperation states jointly govern control actions. The framework also considers the rehabilitation autonomy continuum, ethical and regulatory requirements, and long-term deployment of continuously adapting robotic systems. Finally, we outline a ten-year research roadmap and grand challenges, positioning cross-layer knowledge flow as a fundamental design principle for the next generation of assistive and rehabilitative robots.
	\end{abstract}
	
	\tableofcontents

	\section{Introduction}\label{sec-intro}
	\subsection{Motivation}\label{sec-motivation}
	Assistive and rehabilitative robots, exoskeletons, robotic walkers, upper-limb rehabilitation arms, powered prostheses, and mobile manipulators that support activities of daily living, are undergoing a quiet but consequential transition. For decades, these systems were designed as accurate followers of prescribed trajectories or as compliant mechanisms that yielded to external force. Today, the expectation has shifted: the robot is expected to understand what the person is trying to do, anticipate how their capability will change over the course of a session or a rehabilitation program, negotiate who is in control at any given moment, and do all of this while guaranteeing that physical contact remains safe under uncertainty, fatigue, and even partial hardware failure. This is a qualitatively different engineering problem than trajectory tracking, and it cannot be solved by improving any single component in isolation. \\
	The dominant response to this shift has been to attach increasingly capable modules onto existing control stacks: an intention-recognition network here \cite{1,2}, a model-predictive controller there \cite{9,10}, a runtime safety monitor bolted on top \cite{14,16}, and a diagnostic layer running in parallel. Each of these modules embodies real progress. Yet the resulting systems remain, architecturally, a federation of loosely coupled black boxes. The intention recognizer does not know when the actuator is thermally derated. The impedance controller does not know that the human’s estimated fatigue has crossed a threshold that should change the assistance ratio. The safety monitor does not know why the planner has proposed an unusual motion, only whether it violates a static constraint. Cooperation, in other words, is present in name but absent in the architecture: nothing in the system exists to make the pieces cooperate with one another about what they collectively know.
	
	\subsection{Central Thesis}\label{sec-central}
	We contend that future assistive and rehabilitative robots will not become meaningfully intelligent simply by scaling up any one ingredient -- larger foundation models for intention recognition \cite{22,23}, more sophisticated nonlinear controllers \cite{180,181,182}, more elaborate safety certificates \cite{14,15,16,17} -- considered independently. They will become intelligent when heterogeneous knowledge is allowed to flow continuously and coherently across the entire control hierarchy, so that a change in what is known at one layer immediately and correctly reshapes what every other layer does. \\
	We propose CLCI: a framework in which knowledge -- acquired from sensors, models, human observation, prior experience, and clinical protocols -- is continuously represented in shared form, fused across modalities, reasoned over, verified against physical and safety constraints, updated as new experience arrives, and propagated bidirectionally between high-level cognition and low-level actuation. In this framing, perception, planning, control, safety, and learning are not separate subsystems that occasionally exchange messages; they are different consumers and producers operating on a single, evolving body of shared knowledge. The central message of this paper is simple to state and, we believe, consequential in its implications:\\
	\textit{Cooperative intelligence emerges from the continuous flow and evolution of knowledge across the entire control hierarchy -- not from the sophistication of any single layer considered in isolation.}
	\subsection{Scope and Contributions}\label{sec-scope}
	This paper is not a survey of existing intent-recognition, control, or learning methods; excellent surveys of each already exist within their respective subfields \cite{1,6,19,20}. Our contribution is instead conceptual and organizational: a way of seeing cooperative intelligence in assistive robotics as a single knowledge-flow problem, together with the specific taxonomies and lifecycle needed to make that view actionable. Concretely, the paper offers six contributions:
	\begin{itemize}
		 \item First, a cross-layer architecture for cooperative control, organized as a knowledge pipeline rather than a controller hierarchy. 
		 \item Second, a taxonomy of six categories of knowledge that jointly underpin cooperative intelligence. 
		 \item Third, a taxonomy of eleven cooperative capabilities that define what it means for an assistive robot to cooperate well. 
		 \item Fourth, an explicit knowledge lifecycle -- acquisition, representation, fusion, reasoning, verification, update, and sharing -- that spans the entire control hierarchy rather than being confined to any single layer.
		 \item Fifth, a three-state mathematical formulation, extending the classical $u=f(x)$ abstraction with explicit knowledge and cooperation states, building on and unifying differential-game \cite{33}, shared-autonomy \cite{34,35}, and trust-dynamics \cite{37} traditions.
		 \item Sixth, a ten-year roadmap and an accompanying set of grand challenges intended to direct future research effort toward the cross-layer knowledge-flow problem specifically, rather than toward incremental improvement of any single layer in isolation.
	\end{itemize}	 
	
	\subsection{The Rehabilitation Autonomy Continuum}\label{sec-continuum}
	A design consideration that cuts across every capability and knowledge category discussed in this paper is that the appropriate level of robot autonomy is not fixed, but changes systematically across the course of treatment and across patients. In the earliest, acute or therapeutic stage of rehabilitation, a skilled clinician or technician typically retains direct control of the device, using it as a precisely steerable tool rather than delegating any decision authority to the robot; assistive and rehabilitative exoskeletons in this regime are reviewed extensively for both upper- and lower-limb applications \cite{39,40}. As the patient recovers, the appropriate mode shifts toward partial autonomy, in which the patient exercises meaningful control over the device -- initiating steps, selecting locomotion modes, or modulating assistance -- without requiring constant clinical supervision. For patients with permanent and complete loss of volitional motor control, such as some spinal-cord-injury populations, the appropriate long-term mode may instead be full autonomy, in which the device must infer intent and environmental context entirely on its own \cite{39} -- a regime studied in detail for paraplegic exoskeleton locomotion specifically, where the absence of any usable volitional signal from the lower limbs forces autonomy questions that simply do not arise for less severely affected users \cite{124}. At the other end of the same continuum, upper-limb stroke rehabilitation is a clinical context where the therapeutic value often lies precisely in the patient’s own residual coordination effort, and reviews of robotic exoskeletons, for example, arm-coordination rehabilitation after stroke emphasizes that the robot’s role there is to scaffold that residual effort rather than substitute for it \cite{125} -- reinforcing why the appropriate autonomy level cannot be treated as a single global design parameter but must vary with population, and even within a single population, across the course of recovery.\\
	This autonomy continuum matters for the CLCI for a specific reason: it means that the same cooperative capability -- say, human intention understanding (Section \ref{sec-cap-intent}) -- must be realized very differently depending on where the patient currently sits on this continuum. Early in therapy, ``intent" may be almost entirely supplied by the clinician’s commands, with human knowledge (Section \ref{sec-tax-human}) playing a supporting rather than a driving role; late in recovery, or for a fully autonomous deployment, the same capability must carry essentially the entire burden of inferring what the person wants. We treat the current position on this continuum as itself a piece of task and semantic knowledge (Section \ref{sec-tax-task}) -- specifically, as part of the clinical-protocol-stage information that the high-level layer maintains -- so that a single architecture can span the full continuum rather than requiring a categorically different control system at each stage. AI-driven approaches to modulate autonomy and performance across this continuum are surveyed in recent work situating machine learning explicitly within the therapeutic-to-assistive exoskeleton pipeline \cite{39}.
	
	\subsection{Relation to broader Cooperative Agenda}\label{sec-coagenda}
	The argument of this paper -- that cooperation deserves dedicated architectural and technical treatment, rather than emerging as a byproduct of individually capable perception, planning, and control modules -- is a specialization of a considerably broader claim that has recently taken shape as a named research agenda within AI generally. Dafoe et.al \cite{131} argue explicitly that AI research has invested overwhelmingly in individual-agent intelligence and competition, and that comparable investment is needed in cooperative intelligence specifically -- in understanding cooperation, in cooperation-conducive institutions, and in cooperative agents with the technical capacities for communication, commitment, and mixed-motive bargaining, building on a much older tradition establishing that cooperation can emerge and stabilize among self-interested agents through repeated interaction \cite{133}. Conitzer and Oesterheld \cite{132} extend this into a concrete technical research program spanning cooperative game theory, mechanism design, and commitment devices for AI agents specifically .\\
	We see the Cross-Layer Architecture as doing, for physical, embodied, safety-critical human–robot cooperation specifically, what Dafoe et al. \cite{131} call for across AI generally: the general Cooperative AI agenda is developed primarily around discrete-action, communication-mediated multi-agent settings (bargaining, mechanism design, repeated matrix games), which does not by itself reach the continuous-contact, real-time, safety-critical dynamics that define assistive robotics. Conversely, the assistive-robotics literature we draw on throughout Sections \ref{sec-capabilities}–\ref{sec-lifecycle} has, until now, developed its cooperative-control vocabulary largely independently of this broader agenda, missing the chance to import its more mature technical machinery -- equilibrium refinements beyond simple Nash play, formal commitment mechanisms, and multi-agent learning dynamics -- into a domain that could clearly use them. Later in Section \ref{sec-math}, we draw on several specific results from this broader Cooperative AI literature -- on reciprocity, restricted action spaces, and fairness-sensitive objectives -- to strengthen the mathematical grounding of the cooperation state $x_c$, precisely because we regard this connection, as one, this paper should make explicit rather than leave implicit.

	\section{Why Current Cooperative Control Architectures Are Insufficient}\label{sec-need}
	The last decade has produced substantial progress on individual pieces of the cooperative control problem. Intent estimation methods infer a user’s short-horizon goal from kinematic or physiological signals, using approaches ranging from Gaussian process regression \cite{3} and IMU-based gait-transition detection \cite{2} to multimodal deep networks that fuse force and motion history \cite{4,5}. Variable-impedance and admittance controllers modulate compliance to keep physical interaction safe and comfortable, and have matured into a substantial body of control and learning methods in their own right \cite{6,7,8}. Model-predictive control (MPC) formulations incorporate human motion forecasts into the robot’s optimization horizon, whether for part-delivery and handover tasks \cite{9} or for embedded, real-time human-aware navigation \cite{10,11}. Reinforcement learning (RL) has been used to personalize assistance policies, subject increasingly to explicit safety constraints \cite{18,19}. Physics-informed and structure-preserving learning methods, such as Deep Lagrangian Networks (DeLaN), embed physical priors into learned dynamics models so that learned dynamics remain energy-consistent \cite{12,13}, as surveyed extensively for robotics applications specifically \cite{115}. Digital twins provide high-fidelity simulation environments in which robot and human models can be co-developed and tested before deployment, including validated kinematic twins of rehabilitation exoskeletons \cite{27,28} and full digital-twin rehabilitation systems \cite{29}. Large pretrained foundation models offer new capabilities for semantic task understanding and language-conditioned interaction, as demonstrated by vision-language-action models that translate internet-scale pretraining directly into robot control tokens \cite{22,23}.
	Each of these lines of work is valuable, and each addresses a genuine piece of the cooperative control problem. But they share a common limitation: they are conceived, implemented, and evaluated as layer-specific solutions. Intent estimation is evaluated on intent-recognition accuracy; impedance control is evaluated on interaction-force smoothness; MPC is evaluated on tracking performance and constraint satisfaction; RL policies are evaluated on task reward; safety monitors are evaluated on constraint-violation rate \cite{14,15,16,17}. None of these evaluation regimes, nor the architectures that produce them, explicitly asks the question that matters most for cooperative intelligence: does knowledge produced at one layer correctly and safely reach every other layer that needs it, in a form that layer can use, quickly enough to matter?\\
	This gap manifests concretely. A fault-diagnosis module may correctly detect early actuator degradation, but if that knowledge is not propagated to the planning layer, the planner will continue proposing motions that assume nominal actuator health. A human-fatigue estimator may correctly infer rising fatigue, but if that estimate never reaches the low-level admittance controller, the assistance ratio will not adapt. A high-level task planner may correctly infer urgency, but if it cannot see the current safety envelope computed by the low-level layer, it may issue commands that are only revealed as infeasible after they are already in flight. In every case, the missing ingredient is not a better algorithm at any one layer; it is the absence of a designed channel -- shared representation, fusion logic, verification checkpoint, update rule -- through which knowledge produced anywhere in the system can reach anywhere else it is needed, in time and in a form that can be trusted.\\
	This gap is compounded by how the field currently evaluates progress. Benchmarks, challenge datasets, and reported metrics are almost universally scoped to a single layer, which means that a genuinely cross-layer failure -- knowledge that is correct at its point of origin but never reaches the layer that needed it -- is invisible to nearly every existing evaluation protocol. A system can score well on intent-recognition accuracy, well on tracking error, and well on constraint-violation rate, and still fail as a cooperative partner, because none of those three metrics measures whether the intent estimate, the tracking objective, and the constraint set were ever reconciled with one another in the first place. This is not a call to abandon layer-specific metrics, which remain necessary, but a call to recognize that they are not sufficient, and that the field currently lacks any standard way of measuring the property that matters most for cooperation: the fidelity and timeliness of knowledge flow across layers.\\
	We therefore argue for a reframing of the design problem. Instead of asking ``which controller hierarchy should govern this robot,” the field should ask ``what cross-layer architecture should govern the flow of knowledge that makes cooperation possible.” The controller hierarchy is still present in the resulting system, but it is no longer the organizing concept; knowledge flow is.

	\section{A Cross-Layer Architecture for Cooperative Intelligence}\label{sec-architecture}
	\subsection{Overview}
	We propose that a cooperative assistive robot should be organized around a continuous knowledge lifecycle that spans every layer of control. Concretely, the architecture must:
	\begin{itemize}
		\item Acquire knowledge from heterogeneous sources -- sensors, models, human observation, digital twins \cite{27,29}, foundation models \cite{22,23}, clinical protocols, and expert
		demonstration;
		\item Represent that knowledge in a common format that different layers and different knowledge types can share;
		\item Fuse heterogeneous, uncertain, and sometimes conflicting knowledge into a	coherent estimate;
		\item Reason over fused knowledge to make decisions appropriate to each layer’s	timescale and responsibility;
		\item Verify that knowledge and the decisions built on it are physically consistent, safe,
		and sufficiently certain before they are acted upon \cite{14,15,16,17,18,19};
		\item Update knowledge as new experience arrives, without destabilizing control or violating safety guarantees \cite{18,21}; and
		\item Propagate and share knowledge -- both vertically, across the control hierarchy, and horizontally, across robots and platforms \cite{24,30,32}
	\end{itemize}
	These are not sequential, one-shot stages executed once at design time; they are continuously and concurrently active processes running throughout the robot’s operational lifetime, at timescales ranging from milliseconds (low-level control) to sessions and months (rehabilitation progression and lifelong learning).
	
	\subsection{The signature pipeline}\label{sec-pipeline}
	
	The architecture can be summarized by a single organizing Figure \ref{fig:knowledge-flow} -- the signature pipeline of this paper:
	
	\begin{figure}[t]
		\includegraphics[width=\columnwidth]{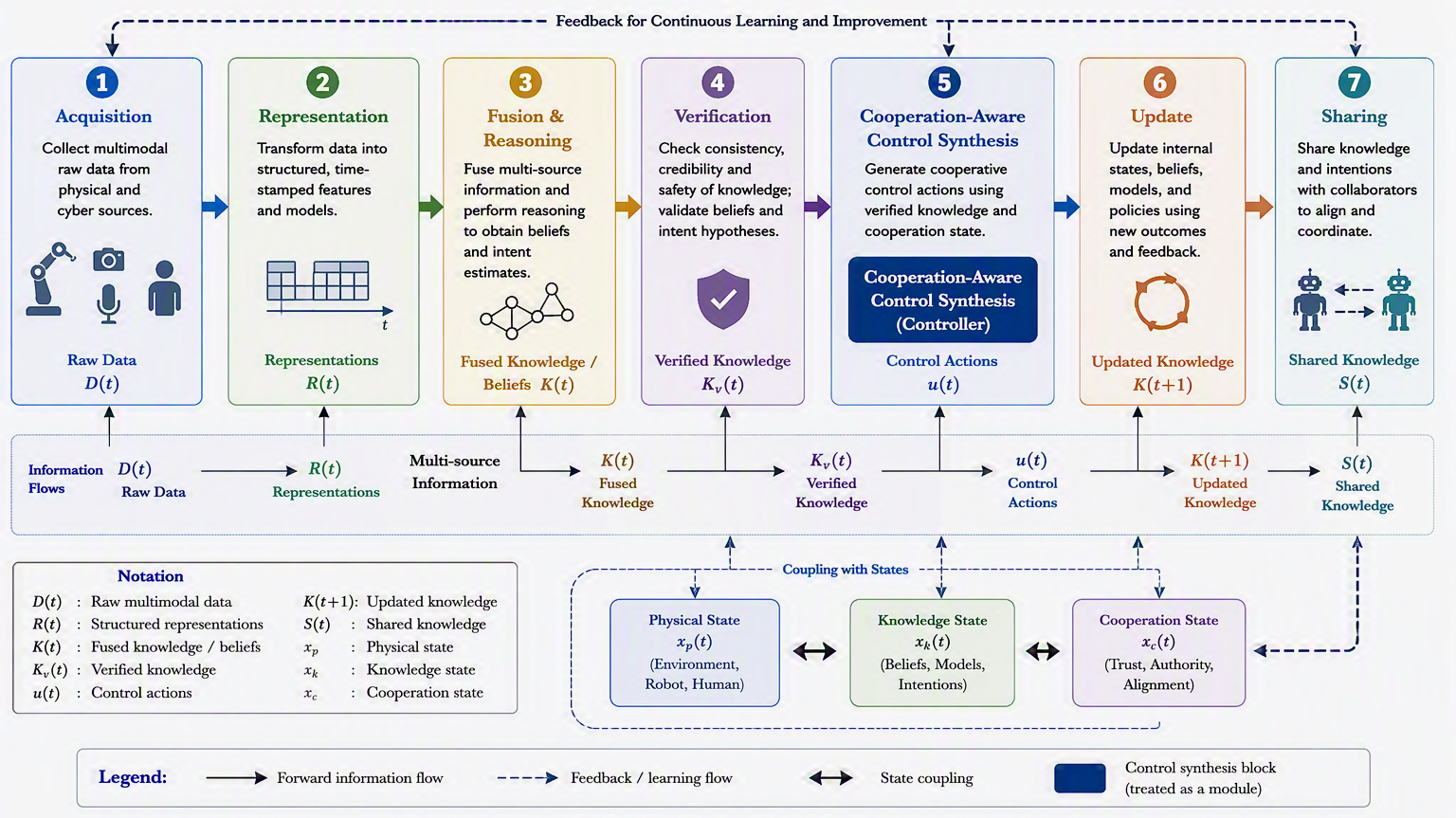}
		\caption{\centering CLCI Knowledge Flow Pipeline. 
		\\
		\raggedright
		{\footnotesize The pipeline transforms raw perception into shared, verified knowledge and cooperative actions through continuous learning, verification and collaboration.}
		}
		\label{fig:knowledge-flow}
	\end{figure}
	Knowledge descends from the high-level layer, where goals and semantic understanding of the task originate, through the mid-level cooperative layer, where decisions about shared authority and assistance are made, to the low-level physical layer, where forces and motions are actually realized in contact with the human. Feedback --	sensed forces, measured human response, actuator health, verification failures -- flows continuously back upward, closing the loop at every level rather than only at the outermost one. Unlike a conventional control hierarchy, in which information generally flows topdown as commands and bottom-up only as raw sensor feedback, the CLCI treats every arrow in this diagram as carrying knowledge: structured, uncertainty-annotated, semantically typed information that any layer can consume, not merely numeric setpoints or raw signals.
	
	\subsection{Timescales and Interfaces of the three layers}\label{sec-timescale}
	Making the pipeline of Section \ref{sec-pipeline} concrete requires being explicit about what each layer actually decides, on what timescale, from what inputs, and with what output -- a decomposition that closely tracks how hierarchical exoskeleton control is already organized in practice, even before any explicit knowledge-flow architecture is imposed on it.\\
	The high-level layer operates on a timescale of seconds to minutes and is responsible for strategic, task-level decisions: selecting the current locomotion mode (level walking, stair ascent or descent, ramp ascent or descent, brisk walking), switching between assistance profiles, and deciding whether the device is currently operating in a rehabilitation mode or a free-living assistance mode. Its typical inputs are user commands (speech, button presses, EMG-based intent detection), environment perception (terrain recognition, obstacle detection, drawing on vision-based environmental-perception systems for lower-limb exoskeletons \cite{64} and on deep convolutional terrain classifiers \cite{65}), and physiological state (fatigue estimates, current stage in the rehabilitation protocol). Its output is the selected task or mode, handed down to the mid-level layer as a piece of task and semantic knowledge (Section \ref{sec-tax-task}).\\
	The mid-level cooperative layer operates on a timescale of tens to hundreds of milliseconds and is responsible for converting the high-level task selection into reference trajectories or torque profiles: recognizing the current gait phase or locomotion sub-phase, and using dynamic movement primitives or comparable representations to generate the desired joint-torque trajectory piecewise across the movement cycle. Its inputs are the task or mode handed down from the high-level layer together with real-time sensor feedback (IMU, EMG, joint encoders, pressure sensors), and its output is a stream of desired joint angle, torque, or velocity targets passed to the low-level layer.\\
	The low-level physical layer operates at millisecond or faster timescales and is responsible for directly driving the actuators -- tracking the commanded torque, position, or velocity references safely, precisely, and robustly, typically via impedance, admittance, or model-predictive control augmented with barrier-function safety filters (Section \ref{sec-cycle-verify}). Its inputs are the commanded targets from the mid-level layer together with direct hardware feedback (motor encoders, current sensors, force sensors), and its output is the physical actuator signal itself, together with real-time protective behavior such as overcurrent or overforce protection.\\
	Systematic reviews of lower-limb exoskeleton control strategies converge on essentially this same three-tier decomposition independently of any knowledge-centric framing \cite{59,60}, which we take as evidence that the decomposition itself is not novel; what the CLCI adds is the requirement that the interfaces between these three tiers carry knowledge objects, with provenance and confidence attached, as emphasized in Section \ref{sec-diff}, rather than the bare numeric setpoints that most existing hierarchical exoskeleton controllers exchange.
	
	\subsection{A Worked Scenario}\label{sec-example}
	To ground the pipeline concretely, consider a lower-limb exoskeleton assisting a stroke survivor during a stair-climbing exercise late in a rehabilitation session. At the high-level layer, task and semantic knowledge encodes the fact that the current clinical protocol calls for graduated reduction of assistance during stair ascent, while human knowledge carries a fatigue estimate that has been rising over the past several minutes, in the manner of learned fatigue- and intent-sensitive assistance models \cite{3,4,5}. These two pieces of knowledge are fused and reasoned over jointly: rather than continuing to reduce assistance as the protocol nominally specifies, the high-level layer proposes a revised, more conservative target that will be presented to the mid-level layer.\\
	
	At the mid-level cooperative layer, this proposal is checked against control knowledge describing which assistance policies are stable in combination with the currently estimated human dynamics \cite{6,7,8}, and against the current cooperation state, which reflects that the user has, in this and prior sessions, expressed a preference for maintaining independence even when fatigued. The mid-level layer must reconcile these considerations -- exactly the kind of conflicting-knowledge problem discussed in Section \ref{sec-chal-conflict} -- and produces a specific assistance-ratio trajectory for the upcoming step.\\
	
	At the low-level physical layer, this trajectory is realized as a time-varying impedance profile, continuously checked against safety knowledge describing verified safe torque and force envelopes for this joint and this user, in the spirit of control-barrier-function safety filters developed for physical human–robot interaction \cite{14,15,16,17}. If sensed interaction forces during the step deviate from what the fused knowledge predicted -- for instance, because the user’s foot placement is less stable than the current biomechanical model assumes -- this deviation is propagated upward immediately as feedback, updating the human-knowledge estimate before the next step is planned, rather than only at the end of the exercise. This single stair-climbing step therefore exercises acquisition, representation, fusion, reasoning, verification, update, and propagation simultaneously, across all three layers, illustrating why we regard the knowledge lifecycle of Section \ref{sec-lifecycle} as the operative unit of analysis rather than any one layer’s internal logic considered alone.

	\subsection{What Distinguishes This Framework from a Conventional Control Hierarchy}\label{sec-diff}
	Three properties distinguish the CLCI from the layered controllers already common in the field. First, the interfaces between layers are knowledge interfaces, not merely signal interfaces: a message passed from the mid-level to the low-level layer is not just a desired impedance value, but that value together with its provenance, its confidence, the assumptions under which it was computed, and a pointer to the knowledge that justifies it. Second, verification is a first-class stage that sits between reasoning and action at every layer \cite{14,15,16,17,18,19}, not a separate safety module invoked only at the boundary of the whole system. Third, update and sharing are designed into the architecture from the outset \cite{20,21,24,30}, rather than treated as an offline retraining process disconnected from the online control loop. Together, these properties are what allow the nine cooperative capabilities discussed next to be realized coherently.
	
	\section{Cross-Layer Cooperative Capabilities}\label{sec-capabilities}
	Rather than organizing this paper around controllers or algorithms, we organize it around the capabilities a cooperative assistive robot must possess. Capabilities are the right unit of analysis because they are what a clinician, caregiver, or user actually experiences and evaluates; the algorithms and control laws that realize them are implementation details that will change as the field matures. We propose eleven cross-layer cooperative capabilities, each of which depends on knowledge drawn from more than one of the six categories introduced in Section \ref{sec-taxonomy}, and each of which requires contributions from more than one layer of the control hierarchy.
	\begin{figure}[t]
		\centering
		\begin{tabular}{@{} l *{6}{c} l @{}}
			\toprule
			\textbf{Cooperative capability} & \textbf{Phy} & \textbf{Hum} & \textbf{Ctrl} & \textbf{Saf} & \textbf{Task} & \textbf{Exp} & \textbf{Layers} \\
			\midrule
			Human intention understanding      & \no & \pr & \no & \no & \se & \se & \LP{H}, \LS{l} \\
			Shared decision making             & \no & \pr & \pr & \no & \no & \no & \LS{m}, \LS{h}, \LS{l} \\
			Adaptive assistance                & \no & \pr & \se & \no & \pr & \no & \LP{H}, \LP{M}, \LP{L} \\
			Safe physical interaction          & \pr & \no & \no & \pr & \no & \no & \LP{L}, \LS{h}, \LS{m} \\
			Motion synchronization             & \pr & \no & \no & \no & \no & \se & \LP{M}, \LP{L} \\
			Trustworthy cooperation            & \no & \no & \se & \no & \no & \se & \LP{H}, \LP{M}, \LP{L} \\
			Resilient cooperation              & \pr & \no & \no & \pr & \no & \no & \LP{H}, \LP{M}, \LP{L} \\
			Personalized cooperation           & \no & \pr & \no & \no & \no & \pr & \LP{H}, \LP{M}, \LS{l} \\
			Lifelong cooperative learning      & \no & \no & \se & \se & \no & \pr & \LP{H}, \LP{M}, \LP{L} \\
			Sim-to-real robustness             & \pr & \no & \no & \no & \no & \pr & \LS{l} \\
			Co-adaptive mutual learning        & \no & \pr & \pr & \no & \no & \no & \LP{H}, \LP{M} \\
			\bottomrule
		\end{tabular}

		 \vspace{5pt}
		 {\footnotesize \pr \ primary knowledge source \quad \se\ secondary \quad
		 	\textbf{H/M/L} primary layer, \textcolor{gray}{h/m/l} secondary layer}
		\caption{The eleven cooperative capabilities of Section \ref{sec-capabilities}, positioned relative to the six knowledge categories of Section \ref{sec-taxonomy} and the three control layers of Section \ref{sec-architecture}. \newline
		{\footnotesize Uppercase, bold \textbf{H/M/L} marks a layer as a primary contributor to that capability -- where the bulk of the capability's actual computation happens, per each capability's ``Contributing layers" description in Section \ref{sec-capabilities}. Lowercase, gray \LS{h}/\LS{m}/\LS{l} marks a layer as a secondary contributor -- involved or informed, but not where the main logic sits. It's the identical primary/secondary distinction already used for the \pr/\se knowledge markers, just applied to the layer dimension instead -- e.g. Safe Physical Interaction shows \textbf{L}, h, m: primarily realized at the low-level layer, with the mid- and high-level layers playing a supporting role (setting/verifying the envelopes it enforces).}}	
		\label{fig:taxonomy}
	\end{figure}

	\subsection{Human Intention Understanding}\label{sec-cap-intent}
	\textbf{Objective}. The robot must infer what the person is currently trying to accomplish -- a short-horizon motion goal, a longer-horizon task objective, or an implicit request for more or less assistance -- from noisy and partial observations.\\
	\textbf{Enabling knowledge}. Human knowledge (biomechanical state, physiological state, motion history, preferences), estimated using methods ranging from Gaussian-process and neural intent estimators to multimodal, force-informed policy learning \cite{3,4,5}, fused with task and semantic knowledge (what goals are plausible in the current context) and experiential knowledge (prior interactions with this or similar users). \\
	\textbf{Contributing layers}. Primarily the high-level layer, which maintains and updates a belief over candidate intents, but the estimate must be continuously informed by low-level force and kinematic signals sensed during physical contact.
	
	\subsection{Shared Decision Making}\label{sec-cap-decision}
	\textbf{Objective}. The robot and the human must jointly determine what happens next, with authority allocated dynamically rather than fixed in advance as either fully autonomous or fully teleoperated, in the sense formalized by policy-blending and hindsight-optimization shared-autonomy frameworks \cite{34,35}.\\
	\textbf{Enabling knowledge}. Control knowledge (which policies are available and their expected outcomes) combined with human knowledge (current preferences, trust, and capability) and cooperation-level state describing how authority is currently shared.\\
	\textbf{Contributing layers}. The mid-level cooperative layer is the natural home for this capability, arbitrating between high-level goals and low-level feasibility while continuously exposing its rationale upward and downward.\\
	\textit{Relating this to the clinical cooperative-control literature}. “Cooperative control” already has an established, although fragmented, meaning within rehabilitation robotics specifically, and it is worth relating our capability-based framing to it explicitly rather than implicitly. Concrete instances already demonstrated in the literature include human-guided cooperative stair-climbing, in which the exoskeleton follows a human-specified trajectory intent while contributing corrective assistance \cite{96}; region-function-based cooperative control, in which the division of authority between human and exoskeleton is defined geometrically over the joint-angle workspace rather than as a single continuous arbitration gain \cite{97}; and control-barrier-function-based safe cooperative control of human–robot network teaming, which extends safety-filtering ideas (Section \ref{sec-cycle-verify}) from a single dyad to a coordinated team \cite{98}. Broader reviews converge on a similar set of named paradigms -- patient-cooperative control for upper-limb rehabilitation \cite{99}, and comparative reviews of lower-limb rehabilitation control strategies more generally \cite{100} -- and a dedicated review of lower-limb exoskeleton cooperative control specifically documents the same fragmentation across paradigms \cite{90} that motivates this paper’s cross-layer framing . We view the CLCI’s shared decision-making capability as a generalization that should be able to express each of these named paradigms as a particular, restricted instance of the more general knowledge-mediated authority-allocation problem, rather than as a competing new paradigm to be added alongside them. Two further precedents are worth noting because they anticipate specific structural features of the CLCI itself: cooperative control combining functional electrical stimulation with a robotic exoskeleton demonstrates cooperation not only between human and robot but between two distinct assistance modalities acting on the same limb \cite{101}, foreshadowing the more general point that the mid-level cooperative layer may need to arbitrate across heterogeneous actuation sources, not only across human-versus-robot authority; and a learning-based hierarchical control scheme explicitly designed for human–robot cooperative manipulation with an exoskeleton \cite{102} is, to our knowledge, one of the closest existing precedents for organizing exoskeleton control as an explicit, learned hierarchy rather than a single monolithic controller. \\
	\textbf{Shared authority} is a closely related aspect of shared decision making. In cooperative assistive robotics, authority should not be viewed as a fixed allocation between human and robot, but as a \textit{dynamic property} that adapts to the evolving knowledge, uncertainty, capabilities, and safety requirements of the cooperative system. Classical human--automation research distinguishes levels of automation across information acquisition, analysis, decision selection, and action execution \cite{93}, while shared-control approaches combine human and autonomous policies rather than assigning complete control to either agent \cite{94,95}.
	
	We therefore formulate authority $a_t$ as a knowledge-flow $K_t$ dependent property:
	\begin{equation}
		a_t = \mathcal{A}\left(K_t\right),
	\end{equation}
	where $K_t = \{x_{p}(t), x_{k}(t), x_{c}(t),\mathcal{U}_t\}$. $x_k$ is the knowledge state, $x_p$ the physical state, $x_c$ the cooperation state, and $\mathcal{U}_t$ the associated uncertainty. Authority can be distributed across hierarchical decisions,
	\begin{equation}
		a_t =
		\left\{a_t^{goal},
			a_t^{route},
			a_t^{traj},
			a_t^{exec}
			\right\},
	\end{equation}
	rather than being transferred globally between human and robot.
	
	For example, in motion planning for a human--exoskeleton system, the human may retain authority over the desired destination and route, while the robot controls dynamically feasible trajectory generation and low-level stabilization. If an unexpected obstacle or high collision risk is detected, newly acquired knowledge can increase robot authority over local trajectory selection while preserving human authority over the overall goal. Conversely, detected actuator degradation can shift authority back toward the human. Thus, knowledge flow induces authority flow:
	\begin{equation}
		K_t
		\rightarrow
		\text{Reasoning}
		\rightarrow
		a_t
		\rightarrow
		\text{Planning/Control}
		\rightarrow
		o_{t+1}
		\rightarrow
		K_{t+1}.
	\end{equation}
	
	This extends conventional shared control by making authority allocation itself part of the cooperative knowledge lifecycle. Policy blending and intent inference provide foundations for combining human and robot policies according to inferred intent and context \cite{140,141}, while shared-control research emphasizes balancing human intent with autonomous assistance \cite{142}. The resulting principle is:
	\begin{equation}
		\boxed{
			\text{Knowledge Flow}
			\rightarrow
			\text{Authority Flow}
			\rightarrow
			\text{Control Flow}.
		}
	\end{equation}
	The key research challenge is therefore to develop mechanisms that can continuously infer, verify, and adapt authority across control layers as knowledge, uncertainty, human capability, task demands, and safety constraints evolve.
	
	\subsection{Adaptive Assistance}\label{sec-cap-adaptive}
	\textbf{Objective}. The level, type, and timing of assistance must continuously adapt to the user’s evolving state -- fatigue, impairment severity, terrain or task difficulty, and progression throughout a rehabilitation program.\\
	\textbf{Enabling knowledge}. Human knowledge (fatigue and biomechanical state estimates) and task/semantic knowledge (clinical protocol stage) fused with control knowledge (which assistance policies are safe and effective at the current state), of the kind produced by adaptive and learning-based variable-impedance controllers \cite{6,7,8} and safety-constrained reinforcement learning \cite{18,19}.\\
	\textbf{Contributing layers}. Spans all three layers: high-level knowledge of rehabilitation stage informs mid-level assistance-policy selection, which is realized as low-level impedance or torque modulation.

	\subsection{Safe Physical Interaction}\label{sec-cap-safe}
	\textbf{Objective}. Continuous management of compliance, transparency, and interaction comfort so that physical contact remains safe under both nominal and off-nominal conditions.\\
	\textbf{Enabling knowledge}. Physical knowledge (contact dynamics, actuator limits) and safety knowledge (verified operating envelopes), increasingly formalized through control barrier functions tailored to physical human–robot interaction and to specific safety standards such as ISO/TS 15066 and ISO 10218 \cite{14,16,17}, fused in real time with sensed interaction forces.\\
	\textbf{Contributing layers}. Primarily the low-level physical layer, but the safe envelope itself is informed by safety knowledge that must be verified and updated by higher layers as conditions change.

	\subsection{Motion Synchronization}\label{sec-cap-sync}
	\textbf{Objective}. Coordinate the temporal and spatial structure of robot motion with human motion so that the two act as a single coupled dynamical system rather than as a leader and a passive follower, echoing the coupled linear-quadratic game formulations used for versatile physical interaction \cite{33}.\\
	\textbf{Enabling knowledge}. Physical knowledge of coupled human–robot dynamics, informed by physics-consistent learned dynamics models such as Deep Lagrangian Networks \cite{12,13}, together with experiential knowledge of prior successful synchronization patterns for this user or user population.\\
	\textbf{Contributing layers}. Mid-level cooperative planning sets synchronization objectives; low-level control realizes them at the timescale of individual motion cycles.
	
	\subsection{Trustworthy Cooperation}\label{sec-cap-trust}
	\textbf{Objective}. The robot’s behavior must be predictable, interpretable, and consistent enough that the human can form and maintain an accurate mental model of what the robot will do next -- a property long studied through dynamic models of operator trust in automation \cite{37}.\\
	\textbf{Enabling knowledge}. Control knowledge (policy structure exposed in interpretable form) and cooperation knowledge (trust state, history of past behavior) rather than any single sensor modality.\\
	\textbf{Contributing layers}. Cuts across all layers, since trust is damaged by inconsistency at any level -- an opaque high-level decision, an erratic mid-level assistance change, or a jerky low-level motion are all trust-relevant events.
	\subsection{Resilient Cooperation}\label{sec-cap-resilient}
	\textbf{Objective}. The robot must degrade gracefully -- rather than fail catastrophically -- in the presence of sensor noise, partial actuator failure, communication delay, or unanticipated human behavior.\\
	\textbf{Enabling knowledge}. Safety knowledge (fault models, verified fallback behaviors), formalized through the same control-barrier and constrained-optimization machinery used for safety verification \cite{14,15,16,17,18,19}, fused with physical knowledge of the current degraded dynamics, and increasingly informed by dedicated robust and adaptive control techniques -- model-reference adaptive control, active disturbance rejection control, sliding-mode control, and nonlinear disturbance observers -- developed specifically to keep lower-limb exoskeletons stable under unmodeled interaction dynamics and external disturbance \cite{82,83}. A concrete instance of this capability is push recovery: a dedicated stepping-strategy controller for lower-limb exoskeletons that detects an external perturbation and generates a corrective step to prevent a fall, rather than simply continuing to track the pre-perturbation reference trajectory \cite{91}. A complementary route to resilience against repeated, structured tracking errors -- as opposed to one-off perturbations -- is iterative learning control, which has been combined with radial-basis-function neural networks to progressively reduce tracking error across repeated gait cycles for lower-limb rehabilitation exoskeletons \cite{92}, illustrating that resilience can be built into an update mechanism operating across trials, not only into a single-trial reactive controller.\\
	\textbf{Contributing layers}. Requires coordinated response across all layers: high-level replanning around the fault, mid-level reallocation of assistance authority, and low-level reconfiguration of the control law -- for instance, a disturbance-observer-based load-torque compensator or a robust sliding-mode assistive-torque controller intervening directly at the actuator level while the mid-level layer reallocates assistance and the high-level layer updates its estimate of remaining device capability \cite{84,85}.

	\subsection{Personalized Cooperation}\label{sec-cap-personal}
	\textbf{Objective}. The robot must build and continuously refine an individualized model of the specific human it is working with, rather than relying solely on population-level models.\\
	\textbf{Enabling knowledge}. Human knowledge accumulated over time, structured as experiential knowledge that persists across sessions, in the manner supported by continual and lifelong learning methods for robotics \cite{20,21}, and increasingly realized through knowledge-transfer-based personalization methods that adapt a population-level controller to an individual’s gait using a comparatively small amount of patient-specific data \cite{71}.\\
	\textbf{Contributing layers}. Primarily high-level and mid-level, since personalization mainly affects goal inference and assistance-policy selection, though low-level parameters (e.g., individualized impedance profiles) are also personalized.\\
	\textit{A phase-structured view of personalization}. Personalization in a rehabilitation context is not a single, static fitting problem but unfolds across recognizable phases of the human–robot relationship. In an early-adaptation phase, the user is primarily learning to work with the device, and the robot’s personalization should be conservative, favoring safety margins over efficiency while it accumulates enough experiential knowledge to trust its individualized model. In a mutual-adaptation phase, the robot actively tunes its assistance to the user’s emerging gait or movement pattern while the user simultaneously adapts their own motor strategy to the device -- a genuinely bidirectional process documented directly in studies of human–exoskeleton co-adaptation during human-in-the-loop optimization \cite{51} and in the broader human–robot mutual-adaptation literature \cite{48,49}. In a stabilization phase, personalization shifts toward gradual, deliberate refinement -- and, where clinically appropriate, gradual reduction of assistance -- to encourage the patient’s own voluntary effort and long-term independence, consistent with assist-as-needed philosophies of rehabilitation. This gradual-withdrawal requirement is not merely a clinical preference but has a formal grounding in collective-risk-dilemma theory: models of long-term collective action under risk of collapse show that agents optimizing only their instantaneous payoff drift toward a “tragedy of the commons” outcome, whereas adding an explicit forward-looking term -- caring about a future, discounted state of the system rather than only the present one -- is what converts that tragedy into a sustained cooperative outcome \cite{134}. We regard unconditional, undiminishing assistance as the rehabilitation-specific instance of exactly this tragedy -- comfortable in the near term, but eroding the patient’s own long-term functional capability -- and we suggest that the stabilization phase’s tapering of assistance should be understood as requiring an explicit discount or caring term over the patient’s projected long-term recovery trajectory within the cooperation state $x_c$ (Section \ref{sec-math-dir2}), rather than as an unmotivated design choice layered on top of an otherwise myopic assistance policy. We treat the current phase as part of the task and semantic knowledge introduced in Section \ref{sec-tax-task}, so that the same personalization machinery can be re-parameterized across phases rather than requiring a phase-specific redesign.
	
	\subsection{LifeLong Cooperative Learning}\label{sec-cap-lifelong}
	\textbf{Objective}. The knowledge underlying all of the above capabilities must continue to evolve over the robot’s entire operational lifetime -- across sessions, across users, and potentially across hardware revisions -- without requiring full redesign or full re-verification each time, a challenge closely tied to the catastrophic-forgetting problem documented across continual-learning research \cite{20,21} and to cross-embodiment transfer efforts such as Open X-Embodiment \cite{24}, and increasingly addressed directly through continual-reinforcement-learning formulations tailored to exactly this non-stationary, lifelong setting \cite{72}.\\
	\textbf{Enabling knowledge}. Experiential knowledge as the primary substrate, but lifelong learning must respect and be constrained by safety and control knowledge at every update.\\
	\textbf{Contributing layers}. All layers participate, since lifelong learning is not confined to any one timescale: some knowledge updates at the timescale of a single motion, some at the timescale of a session, and some at the timescale of months of rehabilitation progress.
	
	\subsection{Sim-to-Real Robustness and Transfer}\label{sec-cap-sim2real}
	\textbf{Objective}. The robot must close the gap between behavior learned or verified in simulation and behavior actually delivered on hardware in contact with a real human, so that capability developed offline -- where data is cheap and safety is not at stake -- reliably transfers to deployment, where both are scarce.\\
	\textbf{Enabling knowledge}. This capability is unusual among the eleven in that it is defined almost entirely in terms of the relationship between two knowledge sources -- simulated experiential knowledge (Section \ref{sec-tax-exp}) and physical knowledge validated on real hardware -- rather than any single category alone. The clearest existing demonstration of this capability at scale is a system in which a detailed 208-muscle musculoskeletal model was coupled to a physics-based simulation of a hip exoskeleton, with a multi-network architecture -- a motion-imitation network generating reference kinematics, a muscle-coordination network mapping torque to muscle activations, and an exoskeleton-control network learning torque outputs -- trained entirely in simulation via dynamics-aware reinforcement-learning rewards and then deployed zero-shot on untethered hardware without any additional human-in-the-loop tuning, yielding significant metabolic-cost reductions across walking, running, and stair climbing \cite{41}. This class of result is enabled by the broader move toward differentiable, scalable physics simulators that make gradient-based policy optimization directly through contact-rich dynamics computationally tractable \cite{119}. Complementary techniques narrow the sim-to-real gap from the other direction: domain randomization, which perturbs simulated masses, friction, delays, and contact parameters during training so that the resulting policy tolerates real-world parameter drift \cite{42}, robust ensemble optimization over the worst-case tail of randomized dynamics \cite{43}, robust and constrained reinforcement learning under explicit model mismatch, which provides theoretical guarantees on worst-case reward degradation and constraint violation even when the simulated and real dynamics disagree \cite{44,45}, and adversarial perturbation training, which injects interaction-force disturbances or adversarial reward terms during training and has been demonstrated directly on a rehabilitation exoskeleton during squat-assistance tasks \cite{46}. A complementary, test-time mechanism -- rapid motor adaptation -- augments a trained base policy with a lightweight module that infers latent dynamics online from recent interaction history, enabling near-immediate recovery from payload or terrain changes that were never seen during simulated training, a capability directly relevant to the rapidly changing dynamics of human–exoskeleton coupling \cite{47}.\\
	\textbf{Contributing layers}. Primarily a property of the knowledge-update and knowledge-sharing stages of Section \ref{sec-cycle-update} and \ref{sec-cycle-share} rather than any single control layer, but it directly determines how much the low-level layer can trust a policy or dynamics model that originated in simulation before it has accumulated real-world verification.
	
	\subsection{Co-Adaptive Mutual Learning Cooperation}\label{sec-cap-mutual}
	\textbf{Objective}. Personalization (Section \ref{sec-cap-personal}) describes the robot adapting to a largely fixed human; co-adaptive cooperation describes the qualitatively different situation in which human and robot adapt to each other simultaneously, each changing their behavior in response to the other’s changing behavior, over a timescale where neither party is holding still.\\
	\textbf{Enabling knowledge}. Human knowledge and control knowledge, but fused and reasoned over jointly rather than treating one as fixed context for adapting the other. This capability is directly illustrated by human-in-the-loop optimization of exoskeleton assistance, in which a real user’s physiological response (metabolic cost, in one landmark demonstration) is used as the objective signal for continuously re-optimizing the robot’s torque-assistance parameters during actual walking, achieving substantial reductions in energy cost relative to no assistance \cite{50}; subsequent analysis of such human-in-the-loop optimization sessions documents the characteristic signatures of genuine co-adaptation -- the human’s own motor strategy shifting measurably in response to the evolving assistance pattern, not merely the assistance pattern converging to a fixed optimum \cite{51}. The general phenomenon of two agents mutually revising internal models of each other over repeated collaborative interaction has been studied directly in human-robot mutual-adaptation frameworks \cite{48} and in identifying the specific interaction patterns through which humans and robots become effective co-learning teammates \cite{49}.\\
	\textbf{Contributing layers}. Spans the mid-level layer, where the joint optimization or mutual-adaptation objective is defined and pursued, and the high-level layer, where the current phase of co-adaptation determines how aggressively the robot should be revising its side of the relationship at any given time.

	\section{Taxonomy of Knowledge for Cooperative Control}\label{sec-taxonomy}
	Existing work on knowledge-informed robot learning has focused overwhelmingly on physics-informed methods -- embedding known physics knowledge into the learned models, a rapidly growing area surveyed extensively from several angles in the broader machine-learning literature \cite{110,111,112,113,114}. This is an important but narrow slice of the knowledge that a cooperative assistive robot actually depends on. We propose a broader taxonomy of six knowledge categories, each of which is necessary and none of which is individually sufficient for cooperative intelligence.
	\subsection{Physical Knowledge}\label{sec-tax-phy}
	Knowledge of the robot’s own dynamics, the dynamics of contact with the human and environment, energy and power constraints, actuation limits, and the kinematic and dynamic constraints that bound feasible motion. This is the category best served by existing physics-informed learning -- most notably Deep Lagrangian Networks and their continuous-time extensions, which parameterize learned dynamics so that they remain consistent with Lagrangian mechanics \cite{12,13} -- and model-based control literature, and it forms the substrate on which the low-level physical layer operates. Where physical knowledge is not known a priori -- for instance, contact-rich interaction dynamics, deformable-object behavior, or actuator and environmental parameters that are difficult to measure or model analytically -- it can instead be learned directly from interaction data, as surveyed extensively for robotic manipulation \cite{164} and demonstrated by data-driven simulators that learn multi-body and contact dynamics purely from observed interactions rather than from governing equations specified in advance \cite{165}.
	
	\subsection{Human Knowledge}\label{sec-tax-human}
	Knowledge about the specific person the robot is cooperating with: inferred intent, biomechanical state (joint angles, muscle activation, gait or reach patterns), fatigue level, comfort, current stage in a rehabilitation program, and preferences. A substantial and growing body of work estimates such quantities online from force, kinematic, and EMG signals using machine-learning intent estimators \cite{1,2,3,4,5}. Unlike physical knowledge, human knowledge is inherently uncertain, time-varying, and only partially observable, and it must be continuously estimated rather than specified once at design time. A modeling choice worth making explicit here -- and one the game-theoretic treatment in Section \ref{sec-math} depends on -- is that the human should be represented as a boundedly rational agent rather than as a perfect optimizer of some fixed objective: fatigue, impairment, and cognitive load all degrade a person’s ability to act on a stable, fully-optimized internal plan, and formal treatments of bounded rationality developed in economics and game theory -- procedural rather than substantive rationality, satisficing rather than optimizing, decision rules limited by memory and computation -- offer a more clinically honest starting point for modeling human behavior than an assumption of exact optimization \cite{138}.
	
	\subsection{Control Knowledge}\label{sec-tax-control}
	Knowledge of, which control and coordination policies are available, their stability and passivity properties, their optimality with respect to task objectives, and the conditions under which they are valid. This category is where variable-impedance control and its learned variants \cite{6,7,8}, differential-game-theoretic coordination strategies \cite{33}, and shared-autonomy arbitration policies \cite{34,35} most directly reside. Control knowledge is what allows the mid-level cooperative layer to select among candidate assistance strategies with a guarantee -- rather than merely a hope -- that the selected strategy is stable when composed with whatever the human is doing. A specific and practically important sub-category is knowledge of how to remain stable under unknown human-robot interaction dynamics: robust and adaptive control techniques -- model-reference adaptive control, active disturbance rejection control, and sliding-mode control -- are widely used in exoskeleton design precisely to cope with interaction torques that vary unpredictably with pathology, training stage, and user motivation \cite{82,83}, and disturbance-observer-based compensators have been shown to improve both stability and load-torque tracking performance for assistive exoskeletons operating under such uncertainty \cite{84}. At the low level, this same knowledge underlies model-predictive controllers explicitly designed for human-centered lower-limb assistance \cite{88} and MPC formulations that combine disturbance rejection with rehabilitation-exoskeleton gait tracking \cite{86}, as well as adaptive impedance controllers that estimate joint impedance online to keep assistance matched to the user’s current, rather than assumed, mechanical state \cite{89}, and adaptive fuzzy impedance controllers that fuse EMG-based convolutional-network trajectory estimation directly into the impedance-control loop rather than treating intent estimation and impedance modulation as separate stages \cite{87}.\\
	\textbf{Extending control knowledge to powered prostheses} \\
	Although this paper has emphasized exoskeletons, the control-knowledge category applies equally to powered lower-limb prostheses, and we note this explicitly because the two device classes have historically developed largely separate control literatures despite facing structurally similar cooperative-control problems. Powered-prosthesis control has its own mature sub-repertoire of control knowledge: unified control frameworks spanning multiple ambulation modes within a single control law \cite{103}, variable-impedance control built from human-inspired algebraic curves rather than piecewise-constant impedance parameters \cite{104}, automatically tuned virtual-constraint-based control algorithms that reduce the manual tuning burden per patient \cite{105}, and hybrid volitional control schemes that explicitly blend a volitional (EMG- or intent-driven) control channel with an underlying impedance-based safety channel \cite{106} -- this last example being a particularly direct, device-level instance of exactly the two-tier ``voluntary effort versus safety-preserving assistance” tension that motivated the moral-hazard/effort-preserving considerations discussed elsewhere in this paper. We suggest that the six-category knowledge taxonomy and the knowledge lifecycle of Section \ref{sec-lifecycle} apply without modification to prostheses, and that a unified treatment of exoskeletons and prostheses under the same cross-layer architecture -- rather than as separate literatures -- is itself a modest but genuine contribution of framing the problem in knowledge-centric rather than device-centric terms.

	\subsection{Safety Knowledge}\label{sec-tax-safety}
	Knowledge of verified safe operating regions, probabilistic or worst-case risk models, models of possible actuator and sensor faults, runtime safety certificates, and the verification rules used to check whether a proposed action remains inside the safe envelope. Control barrier functions have become the dominant formal tool for encoding this category in physical human–robot interaction, including hierarchical and uncertainty-aware variants and formulations tied explicitly to safety standards such as ISO/TS 15066 and ISO 10218 \cite{14,15,16,17}, and constrained and Lyapunov-based safe reinforcement learning provides a complementary route to safety knowledge that is learned rather than hand-specified \cite{18,19}. Safety knowledge is distinguished from control knowledge in that it is specifically concerned with bounding worst-case behavior, and it must remain valid even when other knowledge (e.g., an intent estimate) is wrong. Reviews of cooperative control specifically for lower-limb exoskeletons converge on the same conclusion from a clinical-engineering rather than a formal-verification perspective: robust, coupling-aware safety mechanisms are consistently identified as the limiting factor separating a device that merely tracks a reference trajectory from one that can be trusted to cooperate \cite{90}.
	
	\subsection{Task and Semantic Knowledge}\label{sec-tax-task}
	Knowledge of the goals the interaction is meant to achieve, the semantics of relevant objects and the environment, language-based instructions, clinical protocols governing a rehabilitation program, and the broader semantic context in which a given motion is meaningful. Knowledge graphs and scene-graph representations have been used extensively to encode this category for robot manipulation and task planning \cite{25,26}, and vision-language-action foundation models increasingly supply semantic and linguistic grounding directly from internet-scale pretraining \cite{22,23}. This category connects the robot’s low-level physical behavior to the high-level, often clinically defined, purpose of the interaction.
	
	\subsection{Experiential Knowledge}\label{sec-tax-exp}
	Knowledge accumulated from prior demonstrations, prior interactions with this or other users, continual learning updates, simulated experience from digital twins, and experience transferred from other robotic platforms. Continual and lifelong learning methods for neural networks describe how such knowledge can be accumulated without catastrophic forgetting of earlier experience \cite{20,21}; validated exoskeleton digital twins \cite{27,28} and full digital-twin rehabilitation systems \cite{29} provide a natural staging ground for generating and pre-verifying this experience; and cross-embodiment datasets and models demonstrate that experiential knowledge can, under the right representation, transfer across robot platforms rather than remaining locked to a single one \cite{24,32}. Experiential knowledge is what allows the other five categories to improve over time rather than remaining fixed at their initial, design-time values.
	
	\subsection{Mapping Knowledge to Capability}\label{sec-tax-mapping}
	Each of the eleven cooperative capabilities in Section \ref{sec-capabilities} draws on a distinct combination of these six knowledge categories, and each combination must be realized by a distinct combination of control layers. Adaptive assistance (Section \ref{sec-cap-adaptive}), for instance, draws primarily on human knowledge (fatigue, impairment) and task/semantic knowledge (protocol stage), fused at the mid-level layer and realized at the low-level layer; resilient cooperation (Section \ref{sec-cap-resilient}) draws primarily on safety knowledge and physical knowledge, fused and reasoned over at all three layers simultaneously since a fault detected physically must reshape planning and assistance decisions as well as the low-level control law itself; sim-to-real robustness (Section \ref{sec-cap-sim2real}) draws primarily on experiential and physical knowledge, mediated almost entirely through the knowledge-update and knowledge-sharing stages of Section \ref{sec-lifecycle} rather than any single control layer; co-adaptive mutual learning (Section \ref{sec-cap-mutual}) draws on human and control knowledge fused jointly rather than sequentially. This mapping -- knowledge type, to control layer, to cooperative capability -- is itself one of the central design artifacts of the CLCI: it is what allows a system architect to trace, for any given capability, exactly which knowledge must be acquired, fused, and verified, and at which layer, rather than leaving that correspondence implicit in code. We suggest that such a mapping, made explicit at design time and revisited whenever a new capability or knowledge source is added, should become a standard architectural artifact for cooperative assistive robots, analogous to the role that interface specifications already play in conventional software architecture.
	
	\subsection{A more compact categorization of Knowledge}\label{sec-tax-compact}
	A complementary and more compact way of categorizing knowledge for AI-driven control -- used extensively in the broader informed-machine-learning literature -- groups prior knowledge into scientific knowledge (physical laws governing locomotion, muscle dynamics, and musculoskeletal structure, typically expressed as algebraic or differential equations, force–velocity curves, or simulation results from tools such as OpenSim \cite{56}, and surveyed extensively both for machine learning in general \cite{53,54,55} and for biomechanical modeling of lower-limb exoskeletons specifically \cite{57}), domain knowledge (personalized clinical and rehabilitation protocols, expert heuristics, normative gait cycles and phase transitions, typically encoded as finite-state machines, logical rules, or constraint sets, as reviewed for exoskeleton gait-mode switching and rehabilitation control strategies \cite{58,59,60}), contextual knowledge (real-time user intent, terrain and scene perception, and situational safety constraints, drawn from vision- and IMU-based environment classification \cite{64,65} and from the substantial literature on EMG- and IMU-based intent sensing \cite{66}), and, more recently, knowledge learned by foundation models, which increasingly substitute for explicitly authored scientific or domain knowledge by absorbing physical and task regularities directly from large-scale pretraining data \cite{76,77,78}.
	This scientific–domain–contextual framing and our own six-category taxonomy (Section \ref{sec-taxonomy}) are complementary rather than competing: scientific knowledge maps most directly onto our physical knowledge category (Section \ref{sec-tax-phy}), domain knowledge onto our control and safety knowledge categories (Sections \ref{sec-tax-control}–\ref{sec-tax-safety}, particularly where clinical rules and finite-state gait logic are concerned), contextual knowledge onto our human and task/semantic categories (Sections \ref{sec-tax-human}, \ref{sec-tax-task}), and foundation-model-absorbed knowledge onto our experiential category (Section \ref{sec-tax-exp}) once it has been fine-tuned on task-specific data. We adopt our own six-category taxonomy as the primary organizing structure for this paper because it is defined by what the knowledge is about (physical dynamics, the human, control policy, safety, task semantics, experience) rather than how it was originally obtained (scientific derivation, domain expertise, real-time sensing, or large-scale pretraining), which we believe maps more directly onto the control-hierarchy layers that must consume it. But we flag the correspondence explicitly here because a reader more familiar with the informed-machine-learning literature’s scientific/domain/contextual framing \cite{53,54,55} should be able to translate directly between the two without loss of content -- a translation that is itself a small instance of the cross-representation problem discussed in Section \ref{sec-cycle-represent}.

	\section{Lifecycle of Knowledge Across the Control Hierarchy}\label{sec-lifecycle}
	Sections \ref{sec-capabilities} and \ref{sec-taxonomy} established what the robot must know and what for. This section addresses the harder and, we believe, more novel question: how that knowledge is acquired, represented, fused, reasoned over, verified, updated, and shared, continuously, across a control hierarchy operating at radically different timescales -- milliseconds at the physical layer, seconds at the cooperative layer, and sessions-to-months at the level of rehabilitation progression.
	
	\subsection{Knowledge Acquisition}\label{sec-cycle-acquire}
	Knowledge enters the architecture from a heterogeneous set of sources: onboard sensors (force–torque, EMG, IMU, vision), analytical and learned robot dynamics models \cite{12,13}, direct and inferred observation of the human \cite{1,2,3,4,5}, digital-twin simulation \cite{27,28,29}, pretrained foundation models supplying semantic priors \cite{22,23}, clinical protocols and guidelines authored by domain experts, and expert demonstrations collected during design or deployment. A central design question is not merely which sources exist, but how acquisition is scheduled and prioritized: high-frequency physical signals must be acquired continuously, while clinical protocol knowledge may be acquired once and updated only occasionally. The acquisition stage is therefore responsible not just for sensing, but for tagging each piece of incoming knowledge with its source, its expected update rate, and an initial confidence estimate that downstream fusion and verification stages will depend on.\\
	\textbf{A practical robustness hierarchy among acquisition modalities}\\ 
	Not all acquisition channels degrade equally under real-world conditions, and the architecture should encode this asymmetry rather than treating every sensor as equally trustworthy by default. EMG-based intent sensing, while informative, is particularly sensitive to electrode shift, sweat, muscular fatigue, and cross-talk between adjacent muscle groups~\cite{201,202}, whereas IMU-based streams tend to remain comparatively reliable for locomotion segmentation and coarse intent cues; comparative analyses of lower-limb sensing modalities consistently find IMU-based models outperforming EMG-based ones for gait-related tasks \cite{200}, suggesting a pragmatic robustness hierarchy that fusion (Section \ref{sec-cycle-fuse}) should exploit by de-emphasizing EMG contributions as signal quality degrades \cite{66}. Terrain and scene context, similarly, is increasingly acquired through vision-based environment classification -- deep convolutional networks trained to recognize terrain type from onboard cameras \cite{65}, and more recent transformer- and scene-graph-based systems purpose-built for exoskeleton and wearable-robot deployment \cite{64,127}. Acquisition of this contextual knowledge feeds directly into the high-level layer’s task and mode-selection decisions described in Section \ref{sec-pipeline}.\\
	\textbf{Gait-state acquisition} As so much of both the mid-level and low-level layers’ behavior is organized around the current phase of the gait cycle, gait-state estimation deserves separate mention as an acquisition problem in its own right. Recent methods span a wide range of representational choices: predictive locomotion-mode recognition combined with accurate gait-phase estimation across varied terrains \cite{126}, explicitly Bayesian gait-state estimators whose robustness has been analyzed and improved directly \cite{128}, and graph-network-based approaches that treat gait as a periodic dynamical pattern learned via multi-scale graph representations rather than a hand-designed finite-state sequence \cite{129}. This diversity of representational choices for what is nominally ``the same” acquisition problem is itself an illustration of the representation-translation challenge discussed in Section \ref{sec-cycle-represent}: a mid-level layer built around a Bayesian gait-phase estimate and one built around a graph-network gait embedding will require different translation interfaces to the rest of the architecture, even though both are, in our taxonomy, instances of the same human-knowledge category (Section \ref{sec-tax-human}).

	\subsection{Knowledge Representation}\label{sec-cycle-represent}
	This is arguably the foundational open problem of the entire architecture. Physical knowledge is naturally represented as differential equations or learned dynamics functions \cite{12,13}; human knowledge is naturally represented as probability distributions over latent states; safety knowledge is naturally represented as constraint sets or barrier functions \cite{14,15,16,17}; task knowledge is naturally represented symbolically, linguistically, or as a knowledge graph \cite{184,185}; experiential knowledge is naturally represented as trajectories or learned embeddings \cite{24}. No single representation is native to all five.\\
	We see several candidate directions toward a common representation, each with distinct trade-offs. Knowledge graphs and typed ontologies offer an explicit, inspectable structure well suited to task and semantic knowledge, as demonstrated in semantic manipulation-knowledge frameworks and online scene-graph integration systems \cite{25,26}, and can be extended with continuous attributes to carry physical and safety parameters, but scale awkwardly to the millisecond-rate updates required at the physical layer. Probabilistic graphical models and factor graphs offer a principled way to represent uncertainty and dependency structure across heterogeneous variables, and connect naturally to the estimation machinery already used in state estimation, but become computationally expensive as graph size grows \cite{218}. Hybrid symbolic–neural representations \cite{219}, in which a symbolic scaffold (e.g., a scene or task graph) is populated with continuous, learned embeddings at its nodes and edges, offer a promising middle ground, allowing symbolic reasoning to operate over the scaffold while sub-symbolic learning handles the continuous, high-frequency content \cite{109}. Latent structured representations learned end-to-end can be extremely expressive and efficient to update, but sacrifice the interpretability that safety verification and human trust depend on \cite{195,196}. World models, in the sense used in model-based reinforcement learning, offer a unifying representation of predicted future states, and could plausibly serve as the shared substrate at the mid-level cooperative layer~\cite{197}, though extending them to carry explicit safety certificates remains relatively unexplored \cite{198,199}.\\
	\textbf{Representations at different Layers} We believe no single one of these will suffice on its own; the near-term path is a layered representation, in which each layer of the control hierarchy maintains a representation natural to its own timescale (continuous state estimates at the low level, structured/symbolic representations at the high level), connected by explicit, bidirectional translation interfaces rather than a single monolithic representation shared verbatim by every layer. The design and verification of these translation interfaces -- rather than the search for one universal representation -- is, in our view, the more tractable and more urgent research target.\\
	Concrete representation formats are already in use at each layer. At the high level, finite-state machines and logical rule sets remain the dominant representation for domain knowledge such as gait-mode and clinical-protocol logic, precisely because they are auditable by clinicians and straightforward to verify formally; finite-state control has long been used to structure safe transitions between locomotion modes in legged and wearable systems \cite{58}, and systematic reviews of lower-limb exoskeleton control strategies document FSM-based mode switching as a persistent, practically dominant design choice even as learned components are added around it \cite{59,60}. At the low level, port-Hamiltonian representations offer a physics-consistent alternative to generic neural dynamics models: by construction, a network trained to respect port-Hamiltonian structure represents energy flow explicitly, which gives the stability and passivity analysis of Section \ref{sec-math-stability} a natural home in the representation itself rather than requiring passivity to be checked post hoc \cite{61,117}, with recent work incorporating uncertainty quantification directly into the learned port-Hamiltonian structure \cite{116}, and recent physics-informed learning results extend this idea directly to passivity-based tracking control \cite{62}.\\
	At the mid level, a promising but still-emerging option is the ``world model", which represents predicted future states in a form that respects known dynamics constraints while remaining learnable end-to-end from data, illustrated by recent embodied world-model architectures explicitly designed to be physics-informed \cite{63}. Finally, where a symbolic scaffold and a continuous, learned sub-representation must be combined within a single reasoning step rather than merely coexisting at different layers, neuro-symbolic architectures -- including logic tensor networks \cite{156} and related differentiable-logic frameworks \cite{157} -- offer a mechanism for the hybrid symbolic–neural representation described above \cite{158} to actually perform joint inference, rather than merely storing symbolic and sub-symbolic knowledge side by side.

	\subsection{Knowledge Fusion}\label{sec-cycle-fuse}
	
	Fusion \cite{183} must combine knowledge that differs not only in modality but in reliability, update rate, and uncertainty structure. Bayesian fusion \cite{187} provides the classical toolset for combining noisy estimates with known or learned noise models, and remains the natural choice whenever uncertainty can be reasonably modeled as probabilistic. Graph fusion \cite{186}, in which knowledge from different sources is merged as nodes or edges into a shared graph structure, is well suited to combining symbolic task knowledge with continuous physical estimates without forcing either into the other’s native form. Attention-based fusion \cite{188}, borrowed from multimodal learning, allows the relative weight given to different knowledge sources to be learned and to vary contextually -- for instance, weighting a fatigue estimate more heavily late in a session and a terrain estimate more heavily during locomotion, as in recent multimodal intent \cite{190}- and force-fusion policies for human–robot collaboration \cite{4}. Multimodal latent-space fusion \cite{189} learns a shared embedding into which heterogeneous inputs are jointly projected, which can be highly effective but again raises the interpretability concerns already noted in Section \ref{sec-cycle-represent}. Across all of these methods, uncertainty-aware fusion \cite{191}-- explicitly propagating and combining confidence, not only point estimates -- is a hard requirement rather than a refinement, because the verification stage that follows fusion cannot check what it cannot see the uncertainty of \cite{15}.\\
	Fusion is not always beneficial by default. It is worth stating plainly that combining knowledge sources does not automatically improve on using the best single source alone. Fusing time-series bioelectrical signals of different physical origin -- surface EMG and EEG, for instance -- is a genuinely difficult representation-learning problem \cite{192}, and Naïve multimodal fusion can also be brittle: when one modality is degraded, static or indiscriminate fusion may fail to exploit the reliability differences between modalities \cite{193}, motivating adaptive Bayesian weighting, attention-based fusion, and other reliability-aware mechanisms. Hybrid approaches--including graph-based encodings that preserve modality-specific structure within a shared relational representation, latent-space alignment of heterogeneous modalities, and asynchronous EEG–sEMG fusion that explicitly accounts for temporal misalignment have been proposed to address these limitations \cite{220,221,222,223}. More broadly, neuro-symbolic multimodal approaches are emerging as a route toward combining learned representations with explicit relational and logical reasoning \cite{194}. A recent instance combining Bayesian inference over physical parameters with neuro-symbolic structure specifically for robot learning \cite{109} illustrates one concrete way this combination can be realized rather than left as an aspiration. We regard the empirical, task-dependent question of when fusion helps and when it should be deliberately avoided in favor of a robust single-source estimate (per the acquisition-stage robustness hierarchy of Section \ref{sec-cycle-acquire}) as an open and under-studied part of the fusion stage, rather than an assumption the architecture can safely bake in.

	\subsection{Knowledge Reasoning}\label{sec-cycle-reason}
	Reasoning is the stage at which fused knowledge is converted into a decision appropriate to a given layer’s responsibility and timescale. Symbolic reasoning over task and semantic knowledge supports high-level planning and explanation, drawing on knowledge-graph-based task-planning frameworks \cite{25,26}. Causal reasoning allows the robot to distinguish, for example, whether reduced human effort reflects fatigue, distraction, or a change in task goal, which matters because the correct response differs in each case. This capability is a key advantage of causal models because they enable robots to infer cause-and-effect relationships underlying observed human behavior and adapt interventions appropriately \cite{203,204}. This is not a hypothetical requirement: causal-inference methods have already been applied directly to clinical gait data, for instance to isolate the causal effect of a specific surgical intervention on gait kinematics from the many confounding factors present in observational movement data \cite{107}, and to decompose overall gait-pattern differences into causally attributable components \cite{108} -- both are direct precedents for the kind of causal disentanglement (is a change in observed behavior caused by fatigue, by task change, or by some other confounding variable) that this reasoning stage requires. Graph reasoning \cite{205,206,207} operates directly over the fused knowledge graph structure, propagating implications of newly acquired knowledge to related nodes. Foundation models and large language models offer a route to flexible, language-conditioned reasoning about task semantics and instructions -- as demonstrated by vision-language-action models that transfer web-scale semantic knowledge directly into robot action generation and even chain-of-thought reasoning for control \cite{22,23} -- though their outputs must be treated as unverified hypotheses rather than as ground truth, for reasons discussed in Section \ref{sec-cycle-verify}. Constraint reasoning \cite{209} and physics-based reasoning \cite{208} ensure that proposed decisions remain consistent with known physical and safety limits before they are handed to a lower layer. Above all of these sits decision-level reasoning -- typically framed as constrained or multi-objective optimization, in the tradition of differential-game and shared-autonomy formulations of cooperative control \cite{33,34,35} -- that ultimately selects a specific action from among the alternatives that symbolic, causal, and physics-based reasoning have identified as admissible.\\
	\textbf{Reasoning explicitly over multiple, possibly competing objectives}\\
	Cooperative assistive robots rarely optimize a single scalar objective -- comfort, assistance level, metabolic-cost reduction, safety margin, and even longer-horizon therapeutic outcome routinely compete -- the reasoning stage benefits from being framed explicitly as multi-objective sequential decision-making rather than as a single reward function with hand-tuned weights, drawing on the substantial multi-objective reinforcement-learning literature developed for exactly this class of problem \cite{68}. Where the correct trade-off is difficult to specify analytically but easy for a human to judge when shown examples, preference-based reasoning -- learning a reward or ranking function directly from human preference comparisons over candidate behaviors, in the manner introduced for general reinforcement-learning settings \cite{67} -- offers a practical route to encoding therapeutic and comfort trade-offs that resist explicit formalization, and is a natural complement to the shared decision-making capability of Section \ref{sec-cap-decision}.

	\subsection{Knowledge Verification}\label{sec-cycle-verify}
	Verification is the stage most often missing from existing cooperative control stacks, and one of the central novel contributions of this paper’s framing. Before newly acquired or newly reasoned-over knowledge is allowed to influence action, it should be checked for physical consistency (is the estimate compatible with known dynamics?), safety-constraint satisfaction -- increasingly formalized through control barrier functions solved via hierarchical or uncertainty-aware quadratic programming \cite{14,15}, and through frameworks that provide formal probabilistic guarantees via conformal risk control \cite{38} -- and, where tractable, subjected to formal verification against a specification, such as compliance with safety standards like ISO/TS 15066 and ISO 10218 \cite{16,17}. Full formal verification of a learned or high-dimensional component is often intractable at runtime, so verification must also include lighter-weight but continuously active mechanisms: runtime verification that monitors specific, checkable invariants online; confidence and uncertainty estimation attached to every piece of fused knowledge, so that low-confidence knowledge can be down-weighted or flagged rather than acted upon directly; and, when confidence is too low to proceed autonomously, an explicit human-confirmation pathway that temporarily elevates the human’s authority in the shared decision-making loop described in Section \ref{sec-cap-decision}, echoing the arbitration mechanisms of shared-autonomy theory \cite{34,35}. Verification is deliberately positioned as a checkpoint between reasoning and action at every layer of the hierarchy, not as a single gate at the system’s outer boundary, since a decision that is safe at the moment it is reasoned about at the high level can become unsafe by the time it is realized at the low level unless it is re-checked against the low level’s own, more current knowledge.\\
	\textbf{Predictive and reachability-based safety filters}\\ 
	A specific and increasingly mature family of verification mechanisms -- predictive control barrier functions -- extends the standard control-barrier-function safety condition from a purely instantaneous constraint into one that also accounts for the system’s predicted future trajectory under the current policy, closing an important gap through which a myopically safe action can still lead the system into an unavoidable future violation \cite{74}. A broader family of data-driven safety filters unifies this predictive-CBF idea with Hamilton–Jacobi reachability analysis and other predictive methods specifically for systems whose dynamics are uncertain or partially learned, offering a principled menu of verification tools matched to how much of the true dynamics is actually known at verification time \cite{75}; a directly robotics-relevant instantiation of this idea, operational-space control barrier functions, extends CBF-based safety filtering to the task (rather than joint) space, which is often the more natural space in which to express safety constraints on assistive manipulation and interaction \cite{73}.
	
	\subsection{Knowledge Update}\label{sec-cycle-update}
	New experience must be allowed to change what the robot knows, but not in a way that undermines the guarantees the rest of the architecture depends on. Several complementary mechanisms address this tension. Continual and incremental learning update models as new data arrives without requiring full retraining, but must be constrained to prevent catastrophic forgetting of safety-relevant knowledge, a well-documented failure mode of neural networks trained sequentially on non-stationary data \cite{20,21}. Meta-learning allows rapid adaptation to a new user or context from limited data, which is valuable given how costly it is to collect data with human subjects in assistive contexts; the model-agnostic formulation of meta-learning \cite{69} has been adapted directly to exoskeleton assistance, where it enables an assistance policy to adapt across both new users and new locomotion tasks from only a handful of new data points \cite{70}. Safe reinforcement learning, which explicitly constrains policy updates to remain within a verified-safe region of policy space via constrained policy optimization and related Lagrangian and Lyapunov-based methods \cite{18,19}, is a natural fit for updating control knowledge without violating the safety knowledge described in Section \ref{sec-tax-safety}. Experience replay helps stabilize updates by mixing new experience with a curated buffer of past experience, reducing the risk that a single unusual episode disproportionately shifts behavior -- a strategy directly motivated by the continual-learning literature’s account of catastrophic forgetting \cite{20,21}. Adaptive system identification allows physical knowledge itself -- for instance, an actuator’s effective dynamics as it wears -- to be updated online, building on physics-consistent dynamics learning \cite{12,13}. Critically, we propose that every knowledge update, regardless of mechanism, should be required to pass back through the verification stage of Section \ref{sec-cycle-update} -- verification before deployment -- before the updated knowledge is allowed to influence action, closing the loop between the update and verification stages rather than treating them as sequential, one-directional steps.\\
	\textbf{Human-in-the-loop optimization as a live knowledge-update channel}\\ 
	One of the most direct demonstrations that knowledge update need not wait for an offline retraining cycle is human-in-the-loop optimization, in which a real user’s own physiological response is used as the live objective signal for continuously re-optimizing assistance parameters during actual use. In a landmark demonstration, ankle-exoskeleton torque patterns were optimized online against measured human metabolic cost during treadmill walking, reducing metabolic energy consumption by roughly a quarter relative to no assistance, with the approach subsequently shown to generalize across one- and two-ankle configurations, running, and muscle-activity-based optimization objectives \cite{50}. This style of update has since been extended to task-independent, patient-specific optimal adaptive control of hip-exoskeleton assistance for locomotion in neurorehabilitation, using the transferred mechanical work ratio between exoskeleton and human -- rather than metabolic cost, which requires cumbersome cardiopulmonary instrumentation -- as a faster-to-estimate optimization signal obtainable directly from onboard torque sensing \cite{52}. We regard human-in-the-loop optimization as occupying a distinct position in the knowledge lifecycle from either offline training or online adaptive control: it treats the update stage itself as a live, closed loop running throughout deployment, with the human’s physiological or biomechanical response standing in for the reward signal that would otherwise have to be hand-specified or learned from a population.\\
	\textbf{What the update signal should actually be optimizing}\\ 
	A question that human-in-the-loop optimization studies have increasingly had to confront directly is that the choice of objective is not neutral: simulating optimal assistive moments under different explicit objective functions via bilevel optimization shows that the specific choice of what ``optimal assistance” means can change the resulting assistance pattern substantially, so that the update mechanism’s objective is itself a piece of knowledge (arguably task/semantic knowledge, Section \ref{sec-tax-task}) that needs to be made explicit and revisited, not assumed fixed  \cite{121}. This concern is reinforced by machine-learning-and-simulation approaches to personalizing hip-exoskeleton assistance for metabolic-cost reduction \cite{122} and by systematic comparisons of optimized assistance across single- and multi-joint configurations \cite{123}, both of which show that the personalization achieved by an update mechanism is highly sensitive to exactly which joints, objectives, and constraints are included in the optimization -- underscoring why we treat the definition of the update objective, not only the update mechanism itself, as knowledge that must be acquired, represented, and verified like any other.\\
	\textbf{Robustifying updates against simulation-to-reality and model mismatch}\\ 
	Because much of the experiential knowledge that drives updates is generated in simulation before it is trusted on hardware (Section \ref{sec-cap-sim2real}), the update mechanisms above must additionally be robust to the possibility that the simulated and real dynamics disagree. Domain randomization during training -- varying simulated masses, friction, actuation delay, and contact parameters -- produces policies tolerant of exactly this kind of drift and was foundational in closing sim-to-real gaps across robotics more broadly \cite{42}, an idea sharpened by optimizing explicitly for the worst-case tail of the randomized distribution rather than its average \cite{43}. Where the mismatch between simulated and real dynamics can be bounded rather than eliminated, robust and constrained reinforcement-learning formulations provide policy updates with theoretical guarantees on worst-case reward degradation and constraint violation under that bounded mismatch \cite{44,45} -- a direct, formal counterpart to the empirical robustness that domain randomization pursues.

	\subsection{Knowledge Sharing}\label{sec-cycle-share}
	Knowledge acquired and refined on one robot, or with one user, has value beyond that single deployment, but transferring it safely requires deliberate mechanisms. Shared world models and fleet-learning architectures enable experience collected by individual robots to be aggregated into a common knowledge repository, allowing subsequent robots to initialize from stronger priors and benefit from the collective experience of the fleet \cite{210}. Transfer learning and cross-platform embeddings allow knowledge learned in one embodiment’s representation to be mapped into another’s, provided the underlying representation is structured enough to support such mapping \cite{211,212} -- reinforcing the representation design choices discussed in Section \ref{sec-cycle-represent} -- as demonstrated at scale by the Open X-Embodiment dataset and RT-X models, which show positive transfer of manipulation skill across 22 distinct robot embodiments \cite{24}, and by real-to-sim-to-real frameworks that transfer object-centric experience across embodiments without requiring teleoperation data on the target robot \cite{32}. Federated learning allows knowledge to be aggregated across multiple deployments without centralizing raw, potentially sensitive human data, which is particularly relevant given the clinical and personal nature of human knowledge in this domain; federated frameworks have already been proposed specifically for networks of stroke-rehabilitation robots \cite{30} and for privacy-preserving robotic surgery \cite{31}. Robot foundation models, trained across many embodiments and tasks \cite{22,23,24}, offer a longer-term route to knowledge that is transferable by construction rather than by post-hoc adaptation, and this direction is now the subject of dedicated survey treatments spanning applications, open challenges, and likely future directions for foundation models in robotics generally \cite{76}, their specific relevance to manipulation learning \cite{77}, and the broader landscape of robot learning conducted in the foundation-model era \cite{78}. Simulation-to-real transfer and digital twins \cite{27,28,29,32} allow experience to be generated and pre-verified in simulation before it is trusted on physical hardware, providing a natural staging ground for the verification-before-deployment principle of Section \ref{sec-cycle-update} to be applied even to knowledge that did not originate from real interaction.\\
	\textbf{Musculoskeletal simulation as a sharable knowledge source} \\
	A particularly rich and currently under-exploited channel for knowledge sharing in the assistive-robotics domain specifically is musculoskeletal simulation. Open, community-maintained simulation frameworks that couple detailed musculoskeletal models to in silico investigation and data exchange \cite{56}, including differentiable formulations that allow gradients to be propagated directly through the musculoskeletal and exoskeleton dynamics for control optimization \cite{118}, already provide a shared substrate from which task-level scientific and physical knowledge (Section \ref{sec-tax-phy}) can be pretrained and then exported to many different exoskeleton designs, exactly as demonstrated by the zero-shot simulation-to-hardware transfer discussed in Section \ref{sec-cap-sim2real} \cite{41}. Because such musculoskeletal models are largely embodiment-independent, a given patient's estimated muscle force-velocity relationships do not change with the specific exoskeleton being fitted, making them a natural candidate for cross-device knowledge transfer and reuse across assistive platforms. In contrast, many learned robot-control representations remain tightly coupled to the embodiment on which they were trained \cite{213,214}.\\
	\textbf{Generative AI as a scenario-generation mechanism for shared experiential knowledge}\\ 
	A related but distinct route to sharing knowledge across deployments is to use generative models not to store experience directly, but to synthesize plausible new interaction scenarios that a cooperative policy can be pretrained against before ever encountering a real user \cite{215,216}. Recent visuomotor policy-learning frameworks based on diffusion models generate action sequences directly from visual and proprioceptive observation through an iterative denoising process, offering a expressive and increasingly standard representation for multimodal, temporally extended behavior \cite{79}, and text-conditioned extensions allow such generative policies to be shaped by high-level linguistic instructions in a way that connects naturally to the task and semantic knowledge of Section \ref{sec-tax-task} \cite{80}. In an assistive-robotics context, this suggests a further, currently underused knowledge-sharing pathway: a diverse library of synthetically generated human–robot interaction scenarios -- spanning different impairment profiles, gait patterns, and perturbation types -- could be shared across research groups and platforms in the same spirit as the Open X-Embodiment dataset \cite{24}, but generated on demand rather than collected from real, necessarily limited, patient populations.\\
	\textbf{Knowledge sharing at fleet scale}\\ 
	Knowledge sharing at fleet scale is a collective, not only a pairwise, phenomenon. Most of the sharing mechanisms above are naturally described as pairwise transfer -- one platform’s knowledge informing another’s. Recent work, explicitly bridging complex-systems science and multi-agent reinforcement learning, argues that cooperative intelligence at the scale of a population of interacting learners exhibits genuinely collective dynamics -- attraction-basin structure, path-dependent hysteresis in which strategies a population converges to depend on its learning history, not only its current incentives -- that are not reducible to any single pairwise transfer event \cite{130, 217}. We suggest this is directly relevant to a fleet of assistive robots sharing knowledge through the federated and foundation-model mechanisms above: whether a fleet of exoskeletons converges to a common, effective set of assistance strategies, or instead fragments into path-dependent, locally optimal but globally inconsistent strategies, is plausibly a question about the collective learning dynamics of the fleet as a population, not simply about the fidelity of any one platform-to-platform transfer mechanism -- and one for which the collective cooperative intelligence framework offers formal tools (attraction-basin analysis, convergence-time measurement) that the assistive-robotics literature has not yet applied.

	\section{Cross-Layer Knowledge Flow and its Challenges}\label{sec-challenge}
	\subsection{Knowledge Propagation}\label{sec-chal-prop}
	Knowledge must move in both directions through the hierarchy shown in Section \ref{sec-pipeline}, echoing the general layered-control principle that deliberative, sequencing, and reactive layers must interact as separate but coupled processes rather than a single monolithic loop \cite{159}. Top-down propagation carries goals, task context, and inferred human intent from the high-level layer down toward the mid- and low-level layers, so that low-level control parameters (e.g., desired impedance) are always set in light of the current high-level understanding of what the interaction is for. Bottom-up propagation carries sensed forces, measured human response, actuator health, and verification outcomes from the low-level layer up toward the mid- and high-level layers, so that high-level reasoning is always grounded in the robot’s actual, current physical situation rather than an assumption about it. Crucially, propagation in the CLCI is not simply the exchange of numeric setpoints and raw sensor values already common in layered control; it is the exchange of knowledge objects that carry their own confidence and provenance, in the spirit of reference architectures that attach explicit confidence factors to observed, estimated, and predicted quantities as they move through a command/sensory hierarchy \cite{160}, so that a receiving layer can decide how much weight to give incoming information rather than treating it as ground truth by default.
	
	\subsection{Resolving Conflicting Knowledge}\label{sec-chal-conflict}
	Cooperative assistive robots routinely face situations in which different pieces of knowledge, all individually valid, point toward incompatible actions: task urgency argues for faster motion while degraded actuator health argues for reduced load; a rising human-fatigue estimate argues for reduced assistance intensity while a low battery level argues for reducing total assistance duration; joint-temperature limits argue for reduced torque exactly when task demands are highest. Reconciling such conflicts in real time requires the reasoning stage of Section \ref{sec-cycle-reason} to be explicitly framed as multi-objective optimization rather than as a single-objective controller with ad hoc overrides. Hierarchical arbitration, in which safety-relevant objectives are treated as hard constraints and other objectives are traded off within the resulting feasible set -- as in hierarchical quadratic-programming formulations of control barrier functions \cite{14} and decentralized frameworks that jointly guarantee human safety and multi-robot cooperation \cite{17} -- offers a tractable structure for the most safety-critical conflicts. Pareto-based reasoning allows the robot, or a human collaborator via the shared decision-making capability of Section \ref{sec-cap-decision}, to see and choose among distinct efficient trade-offs rather than have a single resolution imposed silently, echoing the negotiated-equilibrium view of cooperation from differential game theory \cite{33}. Risk-aware decision-making, which explicitly incorporates the verified uncertainty of each competing piece of knowledge (Section \ref{sec-cycle-verify}) rather than treating all knowledge as equally certain -- for instance, via uncertainty-aware predictive control barrier functions \cite{15} or conformal risk control \cite{42} -- is what ultimately allows the system to resolve conflicts in a way that degrades gracefully rather than arbitrarily.\\
	A further, underused mechanism to resolve conflicts is the voluntary and mutual restriction of the admissible action set. The arbitration mechanisms above all resolve conflicts by choosing, at each instant, which competing objective wins. A distinct and complementary mechanism -- developed in the game-theoretic literature on disarmament games -- instead has each party (in our setting, the robot’s control layer and, implicitly, the human) alternately commit to removing certain actions from its own admissible set, escaping outcomes that neither party’s unrestricted play could reach on its own; Deng and Conitzer \cite{135} show, in a repeated-commitment extension of the Prisoner’s Dilemma, that this kind of mutual, staged self-restriction can convert a non-cooperative equilibrium into a cooperative one even when no single player unilaterally committing to a fixed strategy would achieve the same outcome. We suggest that this offers a more principled account of a pattern already implicit in several of this paper’s capabilities -- for instance, the effort-preserving assistance throttling discussed under co-adaptive cooperation (Section \ref{sec-cap-mutual}), or the graduated reduction of assistance in the personalization phases of Section \ref{sec-cap-personal} -- than treating these as ad hoc heuristics: they can instead be understood as the robot voluntarily disarming part of its own available action space (removing “always assist fully” as an option) precisely in order to make a more cooperative long-run outcome credible and reachable.

	\subsection{Knowledge Consistency}\label{sec-chal-consistency}
	Because different layers update at different rates and act on locally available knowledge, a persistent design challenge is ensuring that every layer’s local view remains coherent with the others’, even though perfect synchrony is neither achievable nor necessary -- a tension well documented in decentralized estimation, where forcing a single globally consistent state via a centralized filter is provably not required, and not even possible, once the cross-correlations between locally maintained estimates are unknown \cite{161}. We propose that consistency be maintained not by forcing all layers to share a single, globally synchronized state -- which would undermine the very layering that makes the architecture tractable -- but by requiring that every top-down and bottom-up propagation event (Section \ref{sec-chal-prop}) be timestamped and versioned, echoing recent systems-level treatments of stale propagation and provenance collapse as first-class failure modes in distributed multi-agent knowledge sharing \cite{163}, and recent delay-aware consensus schemes that explicitly down-weight stale information relative to its age rather than treating all incoming updates as equally current \cite{162}, so that any layer can detect when its local knowledge has become stale relative to what has since changed elsewhere, and can trigger a targeted re-verification (Section \ref{sec-cycle-verify}) rather than proceeding on outdated assumptions.

	\section{Mathematical History and a New Perspective of Cooperative Intelligence}\label{sec-math}
	
	Cooperative intelligence between humans and robots has been formalized mathematically along three largely separate historical lines, each originating in a different parent discipline
	and each capturing a different facet of what “cooperation” means. Differential game theory formalizes cooperation as coupled optimization among self-interested agents \cite{136}; shared autonomy and arbitration theory formalizes it as a dynamical or decision-theoretic blending of human and robot control authority; and trust/confidence state-space modeling
	formalizes it as the estimation of a hidden psychological or relational state that governs how authority ought to be allocated over time. Each of these traditions has matured largely
	in isolation from the others, with its own notion of what state variables matter, what is optimized, and what is estimated. Before introducing our own knowledge-informed
	formulation, we review these three directions in turn, since the framework we propose in Section \ref{sec-math} is best understood as an attempt to unify -- rather than replace -- the
	mathematical structures each of them has already established.
	\subsection{Direction 1: Differential Game-Theoretic Formulations}\label{sec-math-dir1}
	The oldest and most mathematically mature of the three directions treats physical human–robot interaction as a differential game: human and robot are modeled as two (or more) players, each with its own cost functional, coupled through shared dynamics and, typically, a shared physical contact point. The robot’s task is not to track a fixed reference but to find
	a control policy that is optimal given that the human is simultaneously optimizing their own, generally unknown, objective.\\
	The clearest instance of this tradition for physical (contact-based) interaction, as opposed to supervisory teleoperation, is the work of Li, Carboni, Gonzalez, Campolo, and Burdet on
	differential game theory for versatile physical human–robot interaction, which frames the interaction as a linear-quadratic differential game and recovers, as special cases of a single
	equilibrium concept, several interaction behaviors -- cooperation, competition, and various assistive regimes -- that had previously been treated as distinct control paradigms
	\cite{33}. This is a foundational result for our purposes because it demonstrates that a single	mathematical object (the game’s equilibrium structure) can generate a spectrum of
	interaction qualities, rather than requiring a different controller for each. \\
	Extending this line to multi-agent settings, an N-player linear-quadratic differential game	formulation has been proposed for human–robot–human physical interaction, in which each player minimizes a weighted combination of tracking error and control effort, and the robot’s difficulty in knowing the humans’ true cost weights is addressed through online recursive-least-squares estimation of those weights, with the resulting Nash equilibrium obtained by solving a set of coupled Riccati equations \cite{146}. A closely related thread applies the same equilibrium concept specifically to haptic collaboration, framing control-sharing between human and robot explicitly as a dynamic negotiation between two players solved for a Nash-optimal outcome \cite{147}. A further variant embeds cooperative-game principles directly inside a distributed model-predictive controller, using a learned recurrent model to forecast the human’s intended trajectory over a rolling horizon and feeding that forecast into the game-theoretic cost. \\
	\textbf{What this direction contributes}? Differential game theory gives cooperative control a rigorous equilibrium concept, a natural way to encode that both agents have their own	objectives (rather than assuming the human is a disturbance to be rejected or a reference to be tracked), and direct compatibility with LQR/Riccati machinery already familiar from optimal control. What it does not by itself provide is any explicit representation of what the robot knows -- the human’s cost weights are typically estimated online as a single vector of parameters, with no separate treatment of the heterogeneous knowledge categories (physical, safety, semantic, experiential) introduced in Section \ref{sec-taxonomy}, and no explicit account of trust, authority allocation, or verification.
	
	\subsection{Direction 2: Shared-Autonomy and Arbitration Formulations}\label{sec-math-dir2}
	The second direction originates in teleoperation and assistive robotics, and treats	cooperation not as a game between two optimizing agents but as an arbitration problem: given a human control input and a candidate autonomous action, how should the two be combined into a single command sent to the robot? The foundational formulation here is Dragan and Srinivasa’s policy-blending formalism, which computes the final command as a convex combination of the human’s input and the robot’s autonomous action, weighted by a confidence-dependent arbitration parameter \cite{34}. Javdani, Admoni, Pellegrinelli, Srinivasa,	and Bagnell reformulated this arbitration problem as a partially observable Markov decision process solved via hindsight optimization, giving the arbitration weight a principled Bayesian interpretation as the robot’s belief over the human’s goal \cite{35}. Reddy, Dragan, and Levine subsequently showed that this same POMDP structure could be solved with deep reinforcement learning rather than hand-designed value functions, removing the requirement of a discrete, pre-specified goal set \cite{148}, and Jeon, Losey, and Sadigh extended the approach to continuous, learned latent action spaces, allowing the human’s lowdimensional input to be mapped into high-dimensional robot commands \cite{149}. A recent representative instance of the arbitration weight itself makes the dependency on	confidence explicit: the arbitration weight is computed as a product of the robot’s	confidence in its inferred target and its confidence in its own autonomous execution, and the final command is a linear blend of human and robot inputs weighted by that product
	\cite{34}, Losey, McDonald, Battaglia, and O’Malley’s review situates these blending and arbitration methods within a broader taxonomy of intent detection, arbitration, and communication mechanisms for physical shared control \cite{150}.\\
	A recent and, for our purposes, particularly important development within this direction reframes the entire arbitration system itself as a dynamical system and applies control theory to analyze it: Aronson and Short model the shared autonomy assistance system from the user’s point of view as a dynamical system with an internal state, an input the user can manipulate, and an output the user observes, showing that a common shared autonomy formulation behaves as a pure integrator and inherits the well-known lag and	lag-related instability problems of integrators when the human tries to change their intended goal \cite{36}. This is the first formulation we are aware of that explicitly separates the internal state of a cooperative system from its externally observed output, and analyzes the pair using standard control-theoretic tools rather than treating arbitration purely as a per time step heuristic.\\
	\textbf{What this direction contributes}? Shared autonomy theory gives cooperative control a	precise account of how human and robot commands should be combined given a measure of confidence, and, in its most recent form, a template for treating the assistance system	itself as a dynamical system with a distinct internal state and output -- a structural idea we adopt directly in Section \ref{sec-math}. What it does not by itself provide is a game-theoretic or optimization-based account of why a particular blend is optimal for two coupled agents with distinct objectives, nor any explicit treatment of trust or cooperation quality as a state that evolves according to its own dynamics over the interaction history.
	
	\subsection{Direction 3: Trust and Confidence State-Space Formulations}\label{sec-math-dir3}
	The third direction originates in human factors modeling, and treats the quality of the cooperative relationship itself -- most often operationalized as trust -- as a hidden state to be estimated from observed performance and interaction history, rather	than as a fixed parameter or a byproduct of arbitration. Early auto-regressive moving average models of operator trust as a function of automation performance and failure history established that trust could be treated as a time-series quantity with its own dynamics rather than a static individual trait \cite{37}. This has since been formalized in fully Bayesian and state-space terms: trust and self-confidence have been modeled jointly as coupled hidden states within a partially observable Markov decision process without an explicit reward function (a POMDP/R), estimated from both behavioral and self-report	observations, revealing that the two states are themselves dynamically coupled to one another and not merely to task performance independently \cite{151}. Complementary work models trust dynamics with an input–output hidden Markov model whose hidden trust state is estimated online and used to select among trust-repair strategies such as apology, promise, or explanation following a robot failure \cite{152}, while a dynamic-Bayesian-network formulation couples an estimated trust state directly to a variable-impedance controller for physical co-manipulation, closing the loop between the estimated psychological state and	the low-level physical control law \cite{153}. More recent work has proposed layered trust models that decompose the hidden state into dispositional, situational, and dynamically	learned components, explicitly incorporating risk perception and ambiguity aversion into the state’s evolution \cite{154}, and has surveyed trust modeling, multimodal state and intention recognition, and adaptive control jointly as a single design problem for human–robot collaboration \cite{155}. \\
	\textbf{What this direction contributes}? Trust/confidence state-space modeling gives cooperative control a principled way to treat cooperation quality as an estimated hidden state with its own dynamics, driven by interaction history rather than recomputed independently at each timestep, and a natural connection to Bayesian filtering and POMDP estimation machinery. What it does not by itself provide is any connection back to the	physical control law beyond, at best, a single scalar gain (as in trust-modulated impedance	control), nor any treatment of the heterogeneous, multi-category knowledge (Section \ref{sec-taxonomy}) that a cooperative assistive robot must also reason over simultaneously.
	
	\subsection{Why a Fourth, Knowledge-Informed Direction is Needed}\label{sec-math-dir4}
	Read together, the three directions are complementary rather than competing, and each has matured by specializing in exactly the dimension the others leave underdeveloped.	Differential game theory specifies what is optimal for two coupled, self-interested agents but says little about what either agent knows or how confident it should be. Shared-autonomy and arbitration theory specifies how to combine human and robot commands given a confidence estimate, and, in its most recent control-theoretic form, how to treat the resulting assistance system as a dynamical system with a distinct state and output -- but it does not itself specify where that confidence estimate comes from, nor how it should evolve as a function of interaction history. Trust and confidence state-space modeling	specifies how cooperation quality evolves as a hidden, estimable state -- but typically as a	single scalar or low-dimensional quantity disconnected from the heterogeneous physical,	safety, and semantic knowledge that a real assistive robot must reason over to act safely.\\
	No existing formulation, to our knowledge, integrates all three: an explicit game-theoretic	or optimization-based account of coupled human–robot objectives, a control-theoretic
	separation of internal cooperation state from observed cooperation output, and an explicit,	multi-category knowledge state feeding both. This is precisely the gap the knowledge-informed cooperative control framework proposed in this paper is intended to fill, and it is	why we now turn to a formulation that treats physical state, knowledge state, and cooperation state as three jointly evolving, but structurally distinct, components of a single control law.
	
	\subsection{Proposed Mathematical Framework: Knowledge-Informed Cooperative Control}\label{sec-math-proposed}
	\subsubsection{Beyond $u=f(x)$}\label{sec-math-beyond}
	Classical control synthesizes a control action as a function of physical state alone, $u=f(x_{p})$, typically obtained by minimizing a cost functional subject to the system’s dynamics and constraints.  This abstraction has served the field	extremely well for regulation and tracking problems, but it has no native place for	knowledge that is uncertain, evolving, and shared between two agents -- human and robot, nor for the state of the cooperation itself, as distinct from the state of the physical plant.\\
	The three directions reviewed above each augment this abstraction in a different way: differential game theory augments it with a second agent’s coupled cost and state; shared-autonomy theory augments it with an arbitration variable derived from confidence; trust modeling augments it with an explicit hidden relational state. We propose that a knowledge-informed cooperative controller, as depicted in Figure \ref{fig-math} should incorporate all three augmentations simultaneously, organized into two additional coupled state variables alongside the
	physical state, so that the control action is generated not from physical state alone, but from three jointly evolving states, which are described below: \\
	\textbf{Physical state:} $x_{p}$, comprises the conventional physical description of the coupled human–robot–environment system: robot joint positions and velocities, human kinematic and
	dynamic state insofar as it is observable, and relevant environmental variables such as	contact geometry. \\
	\textbf{Knowledge state:} $x_{k}$ , comprises the robot’s current beliefs: the fused knowledge graph or equivalent representation described in Section \ref{sec-cycle-represent}, including learned model parameters, confidence and uncertainty estimates attached to each belief, and the outcome of the most	recent verification pass. \\
	\textbf{Cooperation state:} $x_{c}$, comprises variables that describe the relationship between human and robot rather than either agent’s physical configuration alone: the current allocation of
	decision authority, an estimate of mutual trust, the degree of intent agreement between	human and robot, the current synchronization quality of their coupled motion, and the currently selected assistance level.
	
	\clearpage
	\begin{landscape}	
	\thispagestyle{empty}
	\begin{figure}[p]
		\centering
		\includegraphics[
		width=1.5\textwidth,
		height=1.5\textheight,
		keepaspectratio
		]{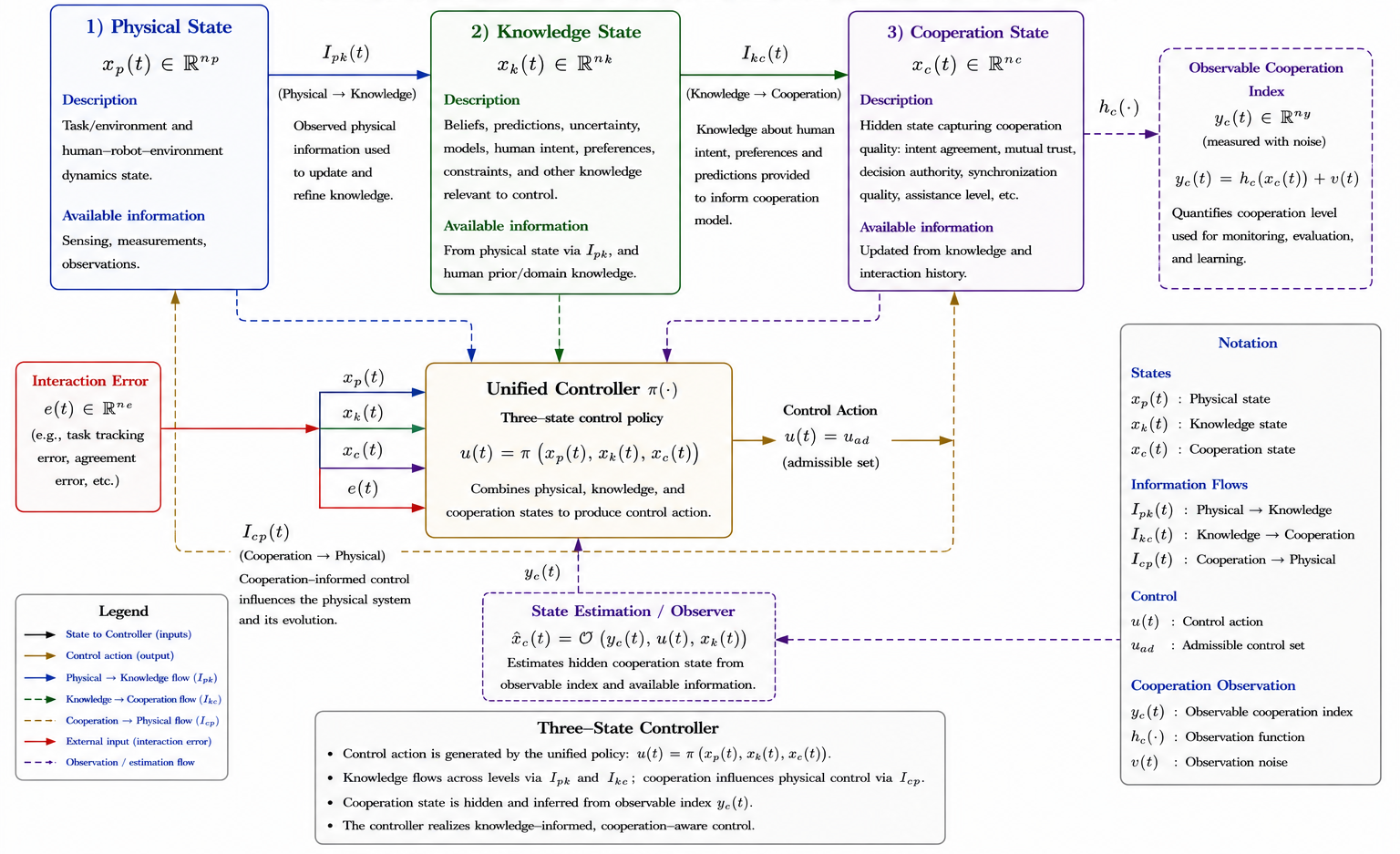}
		\caption{Unified Controller: Three State Framework and Information Flows}
		\label{fig-math}
	\end{figure}
	\end{landscape}
	\clearpage
	
	\subsubsection{The Unified Cooperative Controller}\label{sec-math-unified}
	We propose that the control action be written as: 
	\begin{equation}
		u(t)= \pi\Big(x_{p}(t), x_{k}(t), x_{c}(t) \Big)
	\end{equation}
	where $\pi$ is realized, in the CLCI, not as a single monolithic function but as the composition
	of the stages introduced in Section \ref{sec-lifecycle}:
	$$ x_{p}, x_{k}, x_{c} \overset{\text{fusion} \& \text{reasoning}}{\rightarrow} \tilde{x_{k}},\tilde{x_{c}} \overset{\text{verification}}{\rightarrow} \tilde{x_{k}},\tilde{x_{c}} \overset{\text{cooperation-aware control synthesis}}{\rightarrow} u $$
	
	The three states evolve jointly rather than independently. The physical state evolves according to the coupled human–robot–environment dynamics, itself partially informed by the current knowledge state (for instance, an adapted dynamics model changes the effective plant the low-level controller regulates). The knowledge state evolves according	to the acquisition, fusion, reasoning, verification, and update processes of Section \ref{sec-lifecycle}, driven both by new sensor data (a function of $x_{p}$ ) and by the outcome of prior actions. The cooperation state evolves as a function of the interaction history itself -- trust and synchronization quality change as a consequence of how well previous control actions matched human expectations and needs -- making $x_{c}$ dependent on the history of $(x_{p}, x_{k}, u)$ rather than on the instantaneous physical state alone. \\
	This three-state formulation is deliberately abstract rather than a fully specified control	law; its purpose is to give the field a compact, shared mathematical language in which to
	pose cross-layer cooperative control problems -- for instance, stability analysis that must now be stated with respect to the joint $(x_{p}, x_{k}, x_{c})$ system rather than $x_{p}$ alone, or
	verification conditions that must be expressed as constraints jointly over knowledge and cooperation state, not physical state in isolation. We regard the rigorous development of
	stability, passivity, and safety guarantees for systems evolving under this joint dynamics as one of the most consequential open mathematical problems raised by this study.
	
	\subsection{A note on equilibrium concept}\label{sec-math-equilibrium}
	The composition above realizes $\pi$ as a fixed computational pipeline reacting to the current states; it does not yet ask whether the controller itself could be treated as something the robot commits to in a way visible to, and verifiable by, the human -- which is precisely the question addressed by the game-theoretic literature on program equilibrium, in which agents submit conditional strategies (programs) rather than fixed actions, enabling credible cooperation beyond what ordinary simultaneous-move equilibria allow \cite{139}, and by closely related work on approval-directed agents that act according to what a human principal would endorse rather than optimizing a fixed, possibly misspecified objective \cite{137}. We flag this as a promising, currently unexplored extension of $\pi$ rather than a component of the present formulation: a version of the unified controller that could commit, credibly and legibly, to conditional behavior -- “I will cede authority whenever verified safety confidence drops below threshold $\tau$” -- would strengthen the trustworthy-cooperation capability of Section \ref{sec-cap-trust} in a way that scalar confidence outputs alone cannot.
	\subsubsection{Cooperation State as a Controlled, Partially Observed Dynamical System}\label{sec-math-pods}
	Following the control-theoretic reframing of shared autonomy \cite{36} and the state-space	trust literature \cite{37,151,152,153,154,155}, we treat $x_{c}$ as an internal, not-directly-observed state with its own dynamics, driven by an interaction-error signal $e(t)$ that couples it to the physical layer, and reveal it only through a low-dimensional output:
	\begin{equation}
		x_{c}(t+1) = f_{c}\Big(x_{c}(t), e(t), u(t)\Big), \qquad y_{c}(t) = h_{c}(x_{c}(t)) + v(t) 
	\end{equation}
	where $e(t)$ is typically constructed from quantities already computed elsewhere in the	architecture -- the disagreement between the robot’s predicted and the human’s observed action, interaction-force residuals, or task-performance error -- $y_{c}(t)$ is the observable ``cooperation index" (an interpretable confidence or trust score, directly analogous to the
	arbitration weight of \cite{34,35} but now understood as an output rather than a freestanding heuristic), and $v(t)$ is observation noise reflecting that $y_{c}$ is only an imperfect window onto $x_{c}$. Estimating $x_{c}$ from the observed sequence of $y_{c}$ is then a standard filtering problem -- Kalman filtering if $f_{c}, h_{c}$ are linearized, particle or Bayesian filtering if $x_{c}$ is treated as a POMDP belief, as in \cite{151} -- connecting our formulation directly to the estimation	machinery already validated in the trust-modeling literature, while the separation of	internal state from output connects it directly to the dynamical-systems analysis of \cite{11},	allowing properties such as the integrator-lag pathology identified there to be checked	against $f_{c}$ at design time rather than discovered empirically after deployment.
	
	\subsubsection{Game-Theoretic Structure Inside the Control Synthesis Stage}\label{sec-math-synthesis}
	We situate the differential-game tradition (Direction One) not as an alternative to the	above, but as the mechanism by which $\pi$ itself is derived, whenever the interaction is best
	modeled as two agents with distinct, coupled objectives. Let $J_{R}(x_{p}, u_{R}, u_{H};x_{k})$ and $J_{H}(x_{p}, u_{R}, u_{H};x_{k})$ denote robot and human cost functionals over the coupled dynamics $\dot{x}_{p} = g \Big(x_{p}, u_{R}, u_{H} \Big)$, following the linear-quadratic structure of \cite{146}. Rather than solving this game with a static or population-level estimate of the human’s cost weights, we propose that the weights of $J_{H}$ be treated as part of the knowledge state $x_{k}$ -- specifically, as human knowledge (Section \ref{sec-tax-human}) that is continuously fused and updated, in the sense of	Section \ref{sec-cycle-fuse} and \ref{sec-cycle-update}, rather than estimated once via offline recursive least squares as in \cite{2}.
	The resulting equilibrium action
	\begin{equation}
	\begin{aligned}
		u_{R}^{*}(t) &= \underset{u_{R}}{\text{argmin}}J_{R}\Big(x_{p}(t), u_{R}, u_{H}^{*}; x_{k}(t)\Big) \\
		u_{H}^{*}(t) &= \underset{u_{H}}{\text{argmin}}J_{H}\Big(x_{p}(t), u_{R}^{*}, u_{H}; x_{k}(t)\Big)
	\end{aligned}
	\end{equation}
	is then explicitly parameterized by the current knowledge state, so that an update to human knowledge (a revised fatigue estimate, a newly verified biomechanical parameter) immediately reshapes the game being solved, rather than requiring a separate reidentification step. Whenever the arbitration weight $y_{c}(t)$ signals low cooperation quality -- for instance, persistent disagreement between predicted and observed human action -- we propose that the same signal be used to increase the relative	weight the robot places on safety and control knowledge (Section \ref{sec-tax-control}, \ref{sec-tax-safety}) within $J_{R}$, giving	a principled, knowledge-state-mediated link between the cooperation output and the game-theoretic control synthesis that neither Direction 1 (Section \ref{sec-math-dir1}) nor Direction 2 (Section \ref{sec-math-dir2}) provides in isolation
	
	\subsubsection{Why This Constitutes a Genuine Synthesis, Not a Superposition}\label{sec-math-genuine}
	It is worth being explicit about what distinguishes $u = \pi(x_{p}, x_{k}, x_{c})$, with $x_{c}$ and $J_{H}$ structured as above, from simply running a game-theoretic controller, an arbitration layer, and a trust estimator side by side. In the proposed framework, the three directions share state: the human-cost weights that parameterize the game (Direction 1) are themselves entries in the same knowledge state $x_{k}$ that the arbitration output $y_{c}$ (Direction 2) and the trust dynamics $f_{c}$ (Direction 3) are computed from and act upon. A revision to one -- say, a verified update to the human’s fatigue-dependent cost weight -- is therefore visible, through $x_{k}$ , to all three simultaneously, rather than requiring a separate
	synchronization mechanism between three independently maintained modules. This is the same cross-layer knowledge-flow principle argued for in Sections \ref{sec-architecture} and \ref{sec-challenge} of this paper, now applied specifically to the mathematics of cooperation itself: cooperative intelligence, in this formulation, is not the sum of a game solver, an arbitration rule, and a trust filter, but the joint evolution of $(x_{p}, x_{k}, x_{c})$ under a control law that lets each of the three mathematical traditions read from, and write to, a single shared knowledge state.
	
	\subsection{Stability and Passivity Under Evolving Knowledge}\label{sec-math-stability}
	Classical passivity-based arguments for physical human–robot interaction establish that the interconnection of two passive subsystems -- human and robot -- remains stable provided the energy each subsystem injects into the interaction port is appropriately bounded. This argument is typically made with respect to a fixed controller acting on the physical state $x_p$, of the kind realized by variable-impedance control \cite{6,7,8}. Once the controller itself is a function of an evolving knowledge state $x_k$, as in the unified controller above, the passivity argument must be extended to account for the possibility that $x_k$ changes during an interaction, potentially altering the effective impedance the human perceives mid-motion. We suggest that a productive way to pose this problem is to require that any admissible knowledge update (Section \ref{sec-cycle-update}), including safety-constrained policy updates of the kind produced by constrained reinforcement learning \cite{18,19}, be accompanied by a bound on the resulting change in the energy behavior of $\pi(x_p,x_k,x_c )$, so that passivity can be certified incrementally, update by update, rather than only for a single fixed controller. Similarly, stability of the cooperation state $x_c$ itself -- for instance, ensuring that trust and authority-sharing do not oscillate as the robot and human repeatedly renegotiate control, a pathology closely related to the integrator-lag behavior identified in control-theoretic analyses of shared-autonomy systems \cite{36} -- is a largely unstudied counterpart to the physical-stability question, and one for which even the right formal definition of “stability” remains an open question.
	
	\subsection{Connection to Reinforcement Learning}\label{sec-math-RL}
	The knowledge--cooperation dynamics can be further connected to deterministic reinforcement learning dynamics, providing an analytical bridge between reinforcement learning and cooperative intelligence. Barfuss et al. \cite{143} showed that the deterministic limit of temporal-difference learning algorithms, including Q-learning, SARSA, and actor--critic methods, can be expressed as coupled ordinary differential equations describing the evolution of agents' policies in stochastic games. This provides a dynamical-systems perspective for analyzing whether cooperative policies emerge through fixed points, basins of attraction, or other collective dynamical regimes. This perspective can be extended to the partial-observability setting relevant to assistive robotics, where agents must adapt their policies under perceptual and environmental uncertainty \cite{145}. More broadly, the formulation positions dynamical systems as a level of analysis for multi-agent learning \cite{144}, suggesting that the cooperation state in the proposed architecture can evolve according to
	\begin{equation}
		\dot{x}_c =
		f_c(x_c,x_c, x_k,\pi_H,\pi_R),
	\end{equation}
	where $\pi_H$ and $\pi_R$ denote the evolving human and robot policies. Such a formulation provides a potential analytical route for studying the emergence, stability, and adaptation of cooperative behavior within the proposed architecture.

	\section{Future Cooperative Architecture- A 2035 Vision and Roadmap}\label{sec-future}
	Rather than forecasting which specific algorithms will dominate a decade from now, we describe the capabilities we expect a mature cross-layer architecture to exhibit. A cooperative assistive robot of the mid-2030s should be self-explaining, able to render its current knowledge state and the rationale for a given action into a form a clinician or user can inspect and question in real time. It should be self-verifying, continuously checking its own knowledge and decisions against safety and physical constraints without waiting for an external audit, building on today’s control-barrier-function and safe-RL verification machinery \cite{14,15,16,17,18,19,73,74,75}. It should be self-adapting, personalizing its behavior to a specific user’s evolving capability across an entire rehabilitation program rather than within a single session only, extending today’s continual-learning methods \cite{20,21} to a genuinely lifelong setting (Section \ref{sec-cap-lifelong}), and progressing through the early-adaptation, mutual-adaptation, and stabilization phases described in Section \ref{sec-cap-mutual} without requiring manual re-tuning at each transition. It should be self-healing, automatically reconfiguring its control strategy in response to detected degradation rather than requiring manual recalibration. It should be simulation-native by design, closing the sim-to-real gap as a routine part of its development pipeline rather than as an afterthought, in the manner already demonstrated by zero-shot musculoskeletal-simulation-to-hardware transfer \cite{41} and by domain-randomized and model-mismatch-robust training \cite{42,43,44,45}. It should support cross-embodiment learning, so that experience gained on one physical platform meaningfully improves the performance of a differently shaped one, in the spirit of Open X-Embodiment and RT-X \cite{24} and of real-to-sim-to-real transfer frameworks \cite{32}. It should maintain human digital twins -- persistent, continuously updated models of the specific individuals it cooperates with, extending today’s validated rehabilitation-robot digital twins \cite{27,28,29} -- used to simulate and pre-verify candidate assistance strategies before they are applied physically. It should be capable of continual cooperative intelligence, in which the boundary between “training” and “deployment” dissolves into a single ongoing process, incorporating live human-in-the-loop optimization signals \cite{50,52} as a standing part of the control loop rather than a special-purpose calibration procedure. It should draw on foundation cooperative models -- large pretrained models specifically trained on cooperative interaction data, as distinct from general-purpose vision-language-action models such as RT-2 and PaLM-E \cite{22,23} -- and, at the representation level, on physics-informed world models and generative policy representations, such as diffusion-based visuomotor policies \cite{79} and their text-conditioned extensions \cite{80}, that combine the flexibility of large generative models with explicit physical structure \cite{63}. It should participate in distributed robot cognition, sharing and receiving knowledge from a broader fleet via federated mechanisms already piloted for rehabilitation and surgical robots \cite{30,31}, rather than reasoning in isolation. And, throughout, it should practice knowledge-aware control, in which every control decision is explicitly and traceably a function of the knowledge state described in Section \ref{sec-math}, rather than an opaque mapping from sensors to actuators.
	
	\subsection{Roadmap for the next decade}\label{sec-future-roadmap}
	We propose a roadmap organized around progressive maturation of the knowledge
	lifecycle itself, rather than around specific application milestones:\\
	In the near term, the priority should be establishing shared, if layer-specific, representations (Section \ref{sec-cycle-represent}) and reliable fusion methods (Section \ref{sec-cycle-fuse}) for the most safety-critical knowledge categories -- physical and safety knowledge -- since these are prerequisites for everything that follows, building directly on existing physics-informed dynamics learning \cite{12,13} and control-barrier-function safety formalisms \cite{14,15,16,17}. Concretely, this near-term work should include closing the sim-to-real gap as a routine, benchmarked step in the development pipeline (Section \ref{sec-cap-sim2real}) rather than a bespoke achievement per platform \cite{41,42,43,44,45,46,47}, and establishing the finite-state and logical-rule representations already used for clinical protocol logic \cite{58,59,60} as first-class, verifiable knowledge objects rather than implicit code paths. In the medium term, attention should shift to verification (Section \ref{sec-cycle-verify}) as a first-class, continuously active architectural stage -- including predictive and reachability-based safety filters \cite{73,74,75} alongside today’s control barrier functions -- and to update mechanisms (Section \ref{sec-cycle-update}) that can be trusted to preserve safety guarantees under real deployment conditions rather than only in simulation, extending today’s safe-RL \cite{18,19}, meta-learning \cite{69,70}, and continual-learning \cite{20,21} methods accordingly, and formalizing human-in-the-loop optimization \cite{50,52} as a standing, verified update channel rather than a research-only technique. In the longer term, the field should pursue genuine cross-platform knowledge sharing (Section \ref{sec-cycle-share}) -- building on early cross-embodiment \cite{24,32}, musculoskeletal-simulation \cite{41,56}, and federated \cite{30,31} results -- the co-adaptive mutual-learning capability of Section \ref{sec-cap-mutual} realized as a standard rather than an experimental feature, and the fully realized cross-layer cooperative intelligence described in Section \ref{sec-future}, culminating in assistive and rehabilitative robots whose safety, adaptability, and trustworthiness are properties of the whole knowledge lifecycle rather than any individual algorithm -- supported, throughout, by the auditability and regulatory infrastructure discussed in Section \ref{sec-ethics}.
	
	\section{Grand Challenges}\label{sec-future-challenges}
	
	We pose the following as open research questions rather than as limitations of any existing system, intended to focus community attention on the cross-layer knowledge-flow problem specifically:
	\begin{enumerate}[label=(\arabic*)]
	\item How should heterogeneous knowledge be represented consistently across all layers of the control hierarchy, given that no single representation currently serves both millisecond-rate physical control and session-scale clinical reasoning well?
	\item	Can safety guarantees be established that span perception, planning, learning, and control simultaneously, rather than being proven separately for each layer under assumptions about the others that may not hold in practice -- an open problem even for the most mature current safety formalisms, control barrier functions and safe reinforcement learning \cite{14,15,16,17,18,19}?
	\item	How should robots reconcile conflicting knowledge -- such as task urgency against actuator health -- under hard real-time constraints, in a way that is both provably safe and legible to the human collaborator?
	\item	How can continual learning be made provably stable, so that a robot’s knowledge can keep improving over a lifetime of deployment without any single update risking a safety regression, given that catastrophic forgetting remains only partially solved even in purely computational settings \cite{20,21}?
	\item	Can cooperative knowledge learned on one robotic embodiment transfer meaningfully to another, given that the physical and control knowledge categories are inherently embodiment-specific, and given that current cross-embodiment transfer results, while promising, remain far from universal \cite{24,32}?
	\item	How should trust -- between human and robot, and as a component of the cooperation state introduced in Section \ref{sec-math} -- be represented computationally, measured online, and incorporated into control synthesis, extending decades-old but still largely unresolved models of operator trust \cite{37}?
	\item	Can robots produce explanations of their cooperative decisions that are simultaneously faithful to the actual computation performed and comprehensible to a non-expert user or clinician?
	\item	How should digital twins participate in online learning, rather than serving only as an offline design and testing tool disconnected from the live control loop, as in most current rehabilitation-robot digital twins \cite{27,28,29}?
	\item	Can foundation models, trained predominantly on internet-scale text and image data, become physically grounded enough to serve as reliable sources of task and semantic knowledge in safety-critical physical interaction, beyond the manipulation settings in which vision-language-action models have so far been demonstrated \cite{22,23}?
	\item	What benchmarks and evaluation protocols are needed to assess cross-layer cooperative intelligence as a property of the whole system, given that existing benchmarks evaluate individual layers in isolation?
	\item	Can the sim-to-real gap be closed as a matter of routine engineering practice rather than case-by-case demonstration, given that today’s best results -- zero-shot musculoskeletal-simulation transfer among them \cite{41} -- remain single-policy, single-embodiment achievements rather than a general methodology?
	\item	What regulatory and consent frameworks are appropriate for medical devices whose knowledge state, and therefore whose behavior, is designed to keep changing throughout a person’s lifetime of use, and how should rollback, auditability, and re-certification be built into such frameworks rather than added after the fact?
	\end{enumerate}
	None of these twelve questions is likely to be resolved by a single research group or a single methodological tradition. Question 1 is fundamentally a representation-theory problem; question 2 is fundamentally a formal-methods problem extended to learning systems; questions 3 and 6 are fundamentally decision-theoretic and human-factors problems; questions 4, 5, and 11 sit at the intersection of learning theory and control theory; questions 7 through 9 draw on explainable-AI and grounded-language-learning communities that have historically had little contact with physical human–robot interaction; question 12 is as much a policy and bioethics problem as a technical one. We view this breadth as a feature of the framing rather than an obstacle: precisely because cooperative intelligence is a cross-layer, cross-community problem, progress will require the same kind of deliberate cross-layer collaboration among researchers that the architecture itself demands among software components.

	\section{Ethical, Regulatory, and Long-Term Deployment Considerations}\label{sec-ethics}
	
\begin{figure}[htbp]
		\centering
		\includegraphics[width=0.8\columnwidth]{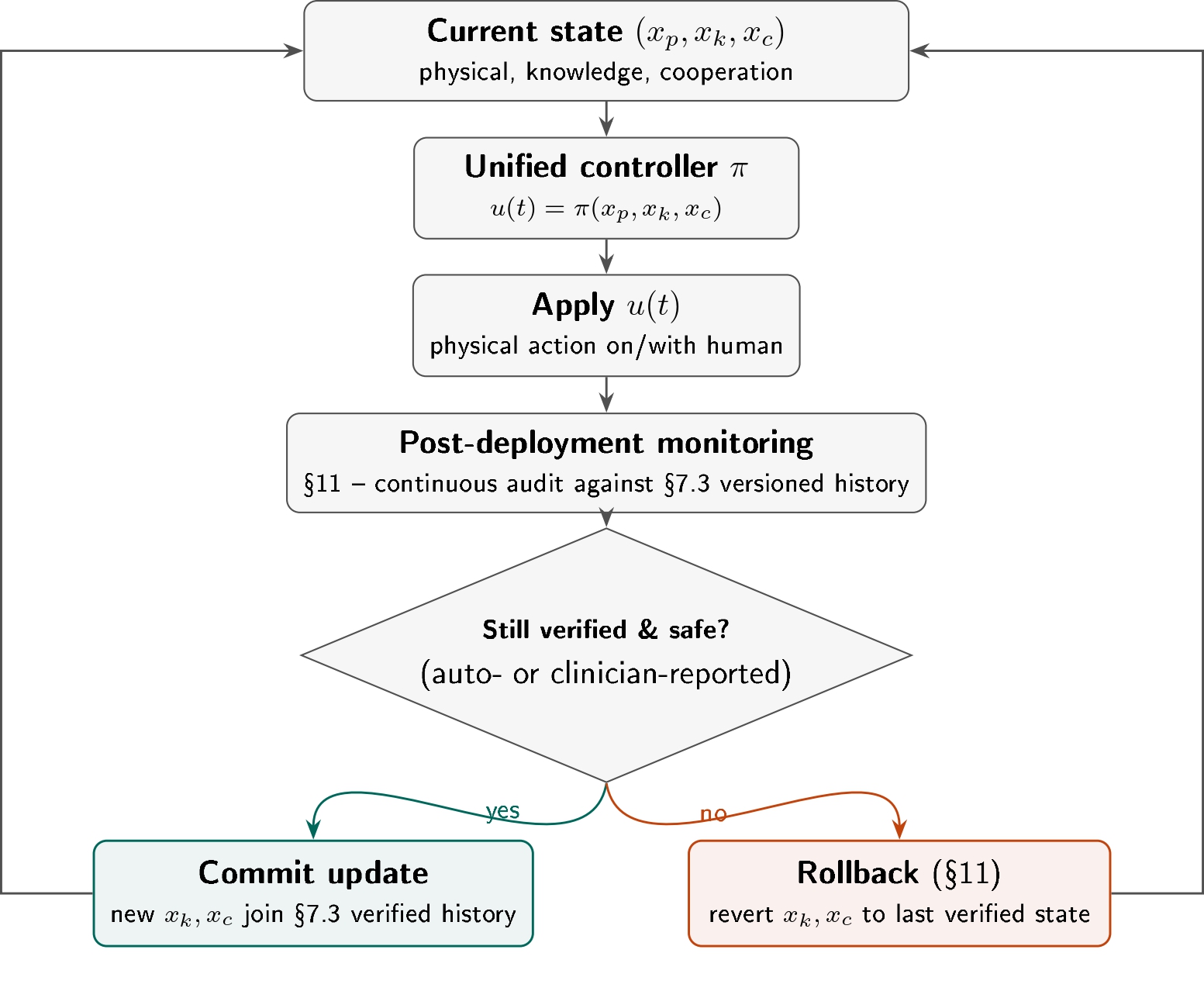}
		\caption{An interplay of Unified Controller and ethical, regulatory and other post-deployment consideration.}
		\label{fig-ethical}
	\end{figure}

	The deployment of assistive and rehabilitative robots introduces ethical and regulatory challenges that extend beyond those encountered in conventional robotic systems. These challenges become particularly important when the robot continuously acquires, updates, and shares knowledge, such that its behavior may evolve throughout long-term interaction with the same user. In this setting, safety and trustworthiness cannot be treated solely as properties established during initial design and certification; they must instead be maintained throughout the entire knowledge lifecycle. This motivates extending the CLCI's emphasis on knowledge provenance, verification, versioning, and controlled update to encompass ethical governance and regulatory compliance. A possible interplay with the unified controller to enforce such considerations is shown in Figure \ref{fig-ethical}.
	
	\textbf{Informed consent and user autonomy.}
	Adaptive assistive robots challenge conventional notions of informed consent because the behavior experienced by a user may change after the initial clinical assessment and device fitting. In rehabilitation robotics, autonomy is itself a multidimensional concept involving the distribution of decision authority between the patient, clinician, and robotic system \cite{167}. This issue is particularly important for powered exoskeletons, for which ethical concerns include user autonomy, dependence, privacy, potential coercion, accessibility, and the distribution of benefits and risks \cite{166}. Consequently, informed consent for a continuously adapting CLCI-based system should not describe only the device's initial assistance policy. It should also communicate what aspects of the system are permitted to change, which data are used for adaptation, how frequently updates may occur, what verification procedures are applied before deployment, and under what circumstances the user or clinician can reject or reverse an adaptation. More broadly, users should retain meaningful human control over safety-critical decisions rather than becoming passive subjects of an autonomous adaptation process.
	
	\textbf{Privacy, data governance, and knowledge provenance.}
	Long-term personalization requires the acquisition of heterogeneous information about the user, potentially including kinematics, interaction forces, physiological signals, motor performance, behavioral patterns, task history, and clinical outcomes. Such longitudinal information can become highly sensitive when aggregated over months or years. Ethical frameworks for artificial intelligence in health therefore emphasize human autonomy, privacy, transparency, accountability, and the responsible governance of health-related data \cite{169}. Within the CLCI, these requirements imply that knowledge should not be represented only by its numerical content or predictive confidence. Each knowledge object should additionally maintain provenance describing its source, acquisition conditions, intended use, uncertainty, authorization status, and update history. This provenance is important not only for privacy and accountability but also for determining whether knowledge acquired from one individual, task, device, or clinical context is appropriate for transfer to another.
	
	\textbf{Safety and lifecycle risk management.}
	Physical interaction with an assistive robot creates a direct coupling between errors in perception, inference, learning, and control and potential physical harm to the user. Existing work on lower-limb medical exoskeletons has identified risks associated with mechanical interaction, control errors, falls, device malfunction, and inadequate testing, while also highlighting the need for appropriate risk-management and regulatory procedures \cite{168}. These concerns motivate treating safety knowledge as a persistent component of the CLCI rather than as a static constraint imposed only at the low-level controller. This view is consistent with established medical-device risk-management principles, which require risks to be identified, evaluated, controlled, and monitored across the device lifecycle \cite{173}. Accordingly, the verification stage of the CLCI should evaluate not only whether a newly learned policy achieves its intended task objective, but also whether the resulting knowledge state remains within previously established safety envelopes.
	
	\textbf{Adaptive behavior and regulatory compliance.}
	A central challenge arises when a medical or rehabilitative robot is capable of changing its behavior after deployment. Conventional certification processes are generally structured around a defined device configuration, whereas machine-learning-enabled systems may undergo controlled modifications as additional data become available. Recent regulatory guidance on machine-learning-enabled medical devices has therefore introduced the concept of predetermined change control plans (PCCPs), under which anticipated modifications, their implementation procedures, and mechanisms for assessing their impact on safety and effectiveness are specified in advance \cite{172}. This concept is closely aligned with the CLCI's knowledge lifecycle. Rather than allowing unrestricted online learning, an adaptive CLCI could define an explicit bounded-update envelope specifying which knowledge variables may change, the magnitude and frequency of permitted changes, the evidence required for verification, and the conditions under which an update may be deployed.
	\\
	This study is particularly relevant within the European regulatory environment. The European Medical Device Regulation (MDR) establishes requirements concerning clinical evaluation, risk management, post-market surveillance, and corrective actions throughout the device lifecycle \cite{170}. Moreover, recent European regulatory guidance has explicitly addressed the interplay between the MDR and the European Artificial Intelligence Act for AI-enabled medical devices \cite{171}. These developments suggest that adaptive assistive robots should not be viewed simply as conventional medical devices with an additional learning component. Their regulatory architecture may need to explicitly account for the relationship between model updates, risk controls, clinical evidence, and post-market monitoring.
	
	The CLCI provides a natural architectural abstraction for such a process:
	\[
	X_{t}
	\rightarrow
	\text{Update}
	\rightarrow
	\text{Verification}
	\rightarrow
	\text{Risk Assessment}
	\rightarrow
	\text{Deployment}
	\rightarrow
	\text{Monitoring}
	\rightarrow
	X_{t+1}
	\]
	where $X = \{x_p , x_k, s_c\}$. Here, a knowledge update is not directly propagated to the controller. Instead, it must pass through verification and authorization mechanisms before becoming part of the deployed knowledge state. Existing design, control, and testing guidelines for wearable robotic exoskeletons already codify a substantial body of safety practice specifically for this device class \cite{120}, and we regard the verification stage (Section \ref{sec-cycle-verify}) as a natural place to encode such guidelines as machine-checkable constraints on the knowledge update, rather than leaving them as design-time documentation disconnected from the running system. This provides a conceptual basis for implementing bounded adaptation and for maintaining an auditable relationship between a deployed behavior and the knowledge from which that behavior was derived.

	\textbf{Rollback, auditability, and accountability.}
	Continuous adaptation also creates the possibility that a previously safe system may become unsafe following an erroneous, poorly calibrated, or distribution-shifted update. This motivates maintaining a versioned history of deployed knowledge states, including the source of each update, the evidence supporting it, verification outcomes, and the identity of the entity authorizing deployment. Such traceability should be considered part of the safety case for long-term deployment rather than merely a software-engineering convenience. Recent reviews of deployed robotic systems emphasize the need for systematic fault identification, prevention, proactive safety, and continuous risk assessment, including in human--robot interaction and medical robotics \cite{177}. Similarly, ISO 13482 establishes requirements for risk reduction in personal-care robots that physically interact with humans \cite{178}, while its application guidelines emphasize risk assessment and risk reduction for close human--robot interaction \cite{179}. For assistive and rehabilitative robots, these principles suggest that a knowledge update should not be directly propagated to the control layer. Instead, updates should pass through verification and safety assessment before deployment, with the ability to revert to a previously verified knowledge state if post-deployment monitoring identifies degraded performance or an emerging safety concern. Such rollback mechanisms would transform auditability from a documentation requirement into an active safety mechanism and provide a basis for attributing responsibility when adaptive robotic systems change their behavior over time.
	
	\textbf{Medical device compliance.} 
	Regulatory frameworks for medical devices were largely designed around fixed-behavior products, and a continuously adapting cooperative controller sits uneasily within that paradigm. We do not attempt to resolve this tension here, but note that the explicit, auditable knowledge-verification trail proposed throughout Section \ref{sec-lifecycle} -- every update tagged with its provenance, its confidence, and the verification checks it passed -- is a natural technical substrate on which future regulatory mechanisms for adaptive medical devices could be built, whether those mechanisms take the form of periodic re-certification, continuous monitoring requirements, or bounded-update envelopes agreed with a regulator in advance. Existing design, control, and testing guidelines for wearable robotic exoskeletons already codify a substantial body of safety practice specifically for this device class \cite{120}, and we regard the CLCI’s verification stage (Section \ref{sec-cycle-verify}) as a natural place to encode such guidelines as machine-checkable constraints rather than leaving them as design-time documentation disconnected from the running system.	Medical-device software lifecycle standards provide an additional basis for treating software evolution as a controlled engineering process rather than an unstructured property of deployment \cite{174}. Within the CLCI, the corresponding knowledge lifecycle could therefore be coupled to explicit version control, change management, verification records, and deployment authorization. The resulting architecture would make it possible to reconstruct not only what the robot did, but also which knowledge state, update, and verification process produced that behavior.
	
	\textbf{Explainability, transparency, and contestability.}
	Explainability becomes particularly important when a robot makes safety-relevant decisions while physically interacting with a vulnerable user \cite{81}. A user or clinician may need to understand why assistance was increased, reduced, delayed, or redirected, particularly when the robot's behavior differs from previous interactions. The ethical governance of AI in healthcare emphasizes transparency and accountability as important conditions for trustworthy deployment \cite{169}. Within the CLCI, explanations should therefore be grounded in the knowledge objects and reasoning processes that actually contributed to a decision, rather than being generated retrospectively by an unrelated explanatory model. For example, an explanation could identify the inferred user intent, relevant physical constraints, estimated confidence, active safety rule, and knowledge version that influenced the selected action. Such explanations could simultaneously support clinical interpretation, user trust, debugging, and regulatory auditing.
	
	\textbf{Cybersecurity and integrity of adaptive knowledge.}
	The long-term deployment of knowledge-driven assistive robots also introduces cybersecurity risks that are qualitatively different from those of isolated robotic controllers. If knowledge can be acquired remotely, shared across devices, or updated through learning mechanisms, malicious or corrupted knowledge may propagate across the architecture and ultimately influence physical actuation. Cybersecurity therefore becomes part of the safety case rather than an independent information-technology concern. Recent regulatory guidance for medical-device cybersecurity emphasizes lifecycle security, risk management, and the protection of software and connected-device functionality throughout deployment \cite{175}. In the CLCI, knowledge provenance, authentication, authorization, integrity checks, and version control should consequently be treated as safety-relevant mechanisms. A knowledge update should be accepted only when its origin and integrity can be established and when its effects remain within the predefined safety and adaptation envelope.
	
	\textbf{Equity, accessibility, and long-term dependence.}
	Finally, adaptive personalization may create new forms of inequity. A system trained or adapted using extensive longitudinal data from well-supported users may perform differently for individuals whose data are sparse, noisy, or poorly represented. Similarly, the cost of highly personalized hardware, clinical supervision, data infrastructure, and maintenance may limit access to adaptive assistive technologies. Ethical assessments of powered exoskeletons have highlighted concerns regarding accessibility, social consequences, and unequal distribution of benefits \cite{166}. Thus, personalization should not be interpreted solely as an optimization objective. The CLCI should also account for representativeness of the knowledge used for adaptation, uncertainty under distribution shift, and mechanisms for detecting when personalization may disadvantage particular users or populations.

	\textbf{Long-term deployment as a knowledge-governance problem.}
	Taken together, these considerations suggest that the responsible deployment of adaptive assistive robots requires more than adding ethical constraints around an otherwise conventional control architecture. In particular, long-term deployment creates intertwined technical, ethical, legal, and social requirements that cannot be addressed independently of robot design. Work on lower-limb exoskeletons has highlighted how regulation of care robotics must extend beyond conventional physical-safety requirements to address issues including safety, liability, privacy, and the relationship between technological design and human needs \cite{176}. Research on autonomy in rehabilitation robotics similarly emphasizes that introducing greater robotic autonomy changes not only the technical control problem but also questions of clinical feasibility, human oversight, and societal acceptance \cite{167}. More broadly, ethical analyses of powered exoskeletons identify autonomy, coercion, data use, accessibility, and inequity as issues that can evolve with the technology and its deployment context \cite{166}. These observations suggest that ethics, regulation, safety, and accountability should become properties of the knowledge lifecycle itself. The CLCI's emphasis on provenance, representation, verification, controlled update, and sharing therefore provides a potential technical substrate through which such governance could be operationalized. In the long term, a trustworthy assistive robot should be viewed not as a static certified artifact, but as a continuously monitored socio-technical system whose physical behavior, knowledge state, and relationship with its user evolve together.

	\section{Conclusion}\label{sec-conclusion}
	We have argued that the central obstacle to safe, adaptive, and trustworthy cooperative assistive robotics is not a shortage of capable algorithms at any individual layer of the control hierarchy, but the absence of a designed architecture through which knowledge can flow coherently across those layers. The proposed Cross-Layer Architecture reframes cooperative control as fundamentally a knowledge-driven process: eleven cooperative capabilities, drawing on six categories of heterogeneous knowledge, realized through a continuous lifecycle of acquisition, representation, fusion, reasoning, verification, update, and sharing, and formalized through a three-state mathematical language -- unifying differential-game, shared-autonomy, and trust-dynamics traditions -- in which physical state, knowledge state, and cooperation state jointly determine intelligent control action. Rather than a conventional survey of existing methods, this paper is intended as an invitation to the field: to treat knowledge flow across the entire control hierarchy as the primary design problem in cooperative robotics, and to build the representational, verification, and update machinery that this problem demands, so that future assistive and rehabilitative robots become intelligent not because any one of their components is powerful in isolation, but because the whole system knows, continuously and coherently, what it is doing and why.
	
	\bibliographystyle{plain}
	\bibliography{all_references}
	
\end{document}